\pdfoutput=1
\documentclass[10pt,twocolumn,letterpaper]{article}

\usepackage[letterpaper,textwidth=6.875in,textheight=8.875in,columnsep=0.3125in,top=0.92in]{geometry}
\usepackage[utf8]{inputenc}
\usepackage[T1]{fontenc}
\usepackage{newtxtext,newtxmath}
\usepackage{microtype}
\usepackage{amsmath}
\usepackage{graphicx}
\usepackage{booktabs}
\usepackage{multirow}
\usepackage{array}
\usepackage[table]{xcolor}
\usepackage{enumitem}
\usepackage[font=small,labelfont=bf,skip=3.5pt,hypcap=false]{caption}
\usepackage{subcaption}
\usepackage{capt-of}
\usepackage{placeins}
\usepackage{float}
\usepackage{titlesec}
\usepackage[numbers,sort&compress]{natbib}
\usepackage[colorlinks=true,citecolor=teal!75!black,linkcolor=blue!65!black,urlcolor=teal!75!black]{hyperref}

\definecolor{accent}{HTML}{007466}
\definecolor{rowhl}{HTML}{EFF7F5}

\titleformat{\section}{\large\bfseries\raggedright}{\thesection.}{0.5em}{}
\titleformat{\subsection}{\normalsize\bfseries\raggedright}{\thesubsection.}{0.45em}{}
\titlespacing*{\section}{0pt}{8pt plus 2pt minus 2pt}{4pt plus 1pt minus 1pt}
\titlespacing*{\subsection}{0pt}{6pt plus 1.5pt minus 1.5pt}{2.5pt plus 1pt minus 1pt}
\titlespacing*{\paragraph}{0pt}{4pt plus 1pt minus 1pt}{0.6em}

\setlist[itemize]{leftmargin=1.15em,itemsep=1pt,topsep=2pt,parsep=0pt}
\setlist[enumerate]{leftmargin=1.35em,itemsep=1pt,topsep=2pt,parsep=0pt}

\newcommand{\ours}{\textsc{Harness4D}}
\newcommand{\oursrgba}{\textsc{Harness4D}\textsubscript{RGBA}}
\newcommand{\posthoc}{\textsc{PostHoc-6}}
\newcommand{\tstar}{\texttt{T*}}
\newcommand{\best}[1]{\textbf{#1}}
\newcommand{\cmark}{\checkmark}
\newcommand{\xmark}{$\times$}

\begin{document}

\twocolumn[{%
  \begin{center}
    {\Large\bfseries Harness4D: Closed-Loop 4D Perception, Topological Verification,\\and Meta-Harness Refinement for Agentic Monocular Real2Sim\par}
    \vspace{0.65em}
    {\normalsize
      Hao Lou\textsuperscript{$*$}\qquad
      Chengyu Zhang\textsuperscript{$*$}\par}
    \vspace{0.3em}
    {\small
      Shanghai Jiao Tong University\\
      \texttt{\{louhao088, charlie.zhang\}@sjtu.edu.cn} \quad $\cdot$ \quad
      \url{https://github.com/zcychar/Harness4D}\par}
  \end{center}
  \vspace{0.35em}
  \centering
  \includegraphics[width=\textwidth]{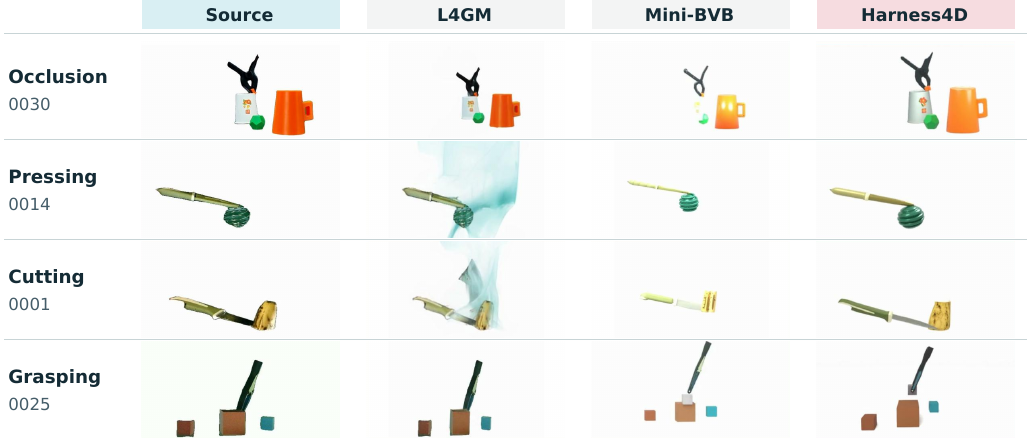}
  \vspace{-0.15em}
  \captionof{figure}{\textbf{Four interactions from a single RGB camera.} Each row compares a source frame with three reconstructions of the same clip from \textsc{MVOIK-4D}. \textsc{L4GM} produces dynamic Gaussians; \textsc{Mini-BVB} and \ours{} produce editable Blender scenes. Compare the cup boundary in \texttt{0030}, the pressing tool in \texttt{0014}, the cut banana in \texttt{0001}, and the gripper and blocks in \texttt{0025}.}
  \label{fig:teaser}
  \vspace{0.75em}
}]

\begingroup
\renewcommand\thefootnote{}
\begin{NoHyper}
\footnotetext{$^*$Equal contribution. Open-source harness and Meta-Harness evolution suite: \url{https://github.com/zcychar/Harness4D}.}
\end{NoHyper}
\endgroup

\begin{center}
  {\normalsize\bfseries Abstract}
\end{center}
\vspace{-0.35em}
{\small\itshape\noindent
Reconstructing editable, physically grounded 4D multi-object interactions from a single monocular video is critical for embodied simulation and interactive 3D content authoring.
Neural 4D Gaussian pipelines—including human-in-the-loop frameworks like \textsc{HAT-4D}—lack watertight meshes, collision shells, and kinematic joints while requiring manual clicks under heavy occlusion.
Conversely, programmatic video-to-Blender agents such as \textsc{Mini-BVB} achieve $100\%$ script execution reliability, yet without metric 4D perception or full-timeline topological verification they suffer severe depth-scale illusions, inter-object penetration, solid-object engulfment, and pale-contour washout.
We present \ours{}, a two-pillar agentic Real2Sim framework that lifts a monocular video into an editable 4D Blender scene with zero human intervention and zero multi-view ground truth at inference.
In \textbf{Pillar~1 (Inner-Loop General Harness)}, a fixed multimodal coding agent operates inside a domain-general sandbox uniting epistemic-aware 4D sensing (\texttt{obs4d}: VGGT-1B, SAM~2.1, CoTracker3, and background-agnostic adaptive foreground routing with depth-edge erosion and explicit \texttt{NaN} occlusion ledgers), configurable $N\!+\!K$ event-window sampling (\texttt{12+4}), on-demand region tracking, and a SHA-256-gated verifier (\texttt{check4d}) enforcing 1-to-1 Hungarian entity-locked Collection-grouped BVH collisions, 6-ray Jordan--Brouwer solid containment, opaque-RGB world lock, and background-relative CIE~Lab silhouette contrast.
In \textbf{Pillar~2 (Outer-Loop \texttt{Meta-Harness})}, a static anti-leakage firewall and paired bootstrap non-regression gate ($98.15\%$ decision-invariant across 729 perturbations) govern a 10-step co-evolution from \textsc{Mini-BVB} to \ours{} via atomic \texttt{promote}, \texttt{rollback}, \texttt{distill}, and \texttt{prune} verdicts—promoting shader-decoupled BSDF refinement (\tstar{}) and general invariants while pruning category-specific post-hoc contact scripts ($\mathcal{K}_{\text{cut}}, \mathcal{K}_{\text{press}}, \mathcal{K}_{\text{grasp}}$) out of the core harness.
Across 40 disjoint \textsc{MVOIK-4D} clips (\textsc{Drive-20} and \textsc{Core-20}), non-rigid cohorts, cluttered-background stress tests ($0.9583$ foreground IoU), and 60-scene MuJoCo~3.3.7 rollouts, \ours{} cuts inter-entity penetration from $78.23\%$ to $9.48\%$ on \textsc{Drive-20} ($+0.69$\,dB Masked PSNR; $0.9003$ V-JEPA~2.1) and by $-60.40$\,pp on \textsc{Core-20} ($0.00\%$ solid containment; $97.54\%$ 4-view contour discernibility), matching HITL \textsc{HAT-4D} in decoupled 3-seed blind VQA retention ($99.21\%$) and Masked LPIPS ($0.1555$ vs.\ $0.1552$) while delivering watertight meshes.\par}
\vspace{0.35em}

\section{Introduction}
\label{sec:intro}

\begin{table*}[t]
\centering
\caption{\textbf{Conceptual comparison against prior monocular 4D reconstruction and agentic Real2Sim paradigms.} \ours{} combines explicit watertight Blender program synthesis with zero-HITL epistemic-aware 4D perception, entity-locked full-timeline topological collision verification, and source-gated rollback.}
\label{tab:paradigms}
\setlength{\tabcolsep}{4.5pt}
\resizebox{\textwidth}{!}{%
\begin{tabular}{@{}lcccccc@{}}
\toprule
\textbf{Method / Family} & \textbf{Explicit Sim Mesh} & \textbf{Zero-HITL Auto} & \textbf{General 4D Sensing} & \textbf{Full-Timeline Collision} & \textbf{Solid-Containment Check} & \textbf{Traceable Rollback} \\
\midrule
L4GM~\cite{ren2024l4gm} / MoVieS~\cite{lin2026movies} & \xmark~(4DGS) & \cmark & \cmark & \xmark & \xmark & \xmark \\
HAT-4D~\cite{li2026hat4d} & \xmark~(4DGS) & \xmark~(HITL) & \cmark~(IKG+SAM3D) & \xmark~(VLM critic) & \xmark & Partial~(regen) \\
BVB / Mini-BVB~\cite{tang2026bvb} & \cmark~(\texttt{.blend}) & \cmark & \xmark~(2D frames) & \xmark & \xmark & \xmark \\
AHa-3D~\cite{xu2026aha3d} & \cmark~(\texttt{.blend}) & \cmark & Static + Human & Single-frame only & \xmark & \xmark \\
CRISP~\cite{wang2026crisp} / Agentic R2S~\cite{chen2026agenticreal2sim} & Planar / MuJoCo & \cmark & Domain-specific & Sim rollout & \xmark & \xmark \\
\midrule
\rowcolor{rowhl}\textbf{\ours{} (Ours)} & \cmark~(\texttt{.blend}) & \cmark & \cmark~(Uncertainty Ledger) & \cmark~(Entity-Locked BVH) & \cmark~(6-Ray Parity) & \cmark~(SHA-256 + \texttt{Meta}) \\
\bottomrule
\end{tabular}%
}
\end{table*}

Real-world manipulation couples 3D object geometry, contact constraints, occlusion permanence, and temporal kinematics—from sliding a cup over a hidden toy and opening an articulated box flap to compressing an elastic coil, slicing fruit, and stacking bricks with a gripper.
Lifting a single monocular RGB video into an \emph{editable, simulation-ready 4D scene} (Real2Sim) is a core bottleneck for embodied policy learning, physical reasoning, and digital twin creation~\cite{li2026hat4d,wang2026crisp,chen2026agenticreal2sim}.
Rather than opaque pixels or point clouds, downstream simulators require explicit watertight meshes, articulated joints, hollow collision shells, and editable keyframes (e.g., Blender \texttt{.blend}).

Existing methods fall into three paradigms, each facing a structural barrier (Table~\ref{tab:paradigms}):
(1)~\textbf{Neural 4DGS models} (\textsc{L4GM}~\cite{ren2024l4gm}, \textsc{DreamScene4D}~\cite{chu2024dreamscene4d}, \textsc{MoVieS}~\cite{lin2026movies}, and \textsc{HAT-4D}~\cite{li2026hat4d}) reconstruct view-consistent appearance, with \textsc{HAT-4D} establishing the Interaction Knowledge Graph (IKG) and \textsc{MVOIK-4D} benchmark; yet 4D Gaussians lack watertight collision geometry, exhibit novel-view floaters (Fig.~\ref{fig:teaser}), and require human-in-the-loop (HITL) clicks under severe occlusion.
(2)~\textbf{Pure coding-agent sandboxes} (\textsc{BVB / Mini-BVB}~\cite{tang2026bvb}) show that multimodal coding agents can author executable Blender scripts directly from video frames ($100\%$ execution success), yet supplying only 2D frames and \texttt{bash} leaves agents blind to metric depth and topological overlap—yielding $71\%\text{--}78\%$ inter-entity penetration and $17.7\%\text{--}30.2\%$ solid-containment cheating (solid cylinders swallowing inner objects).
(3)~\textbf{Static indoor tool-augmented Real2Sim} (\textsc{AHa-3D}~\cite{xu2026aha3d}) equips agents with static room geometry and single-frame placement checks, but collapses $17/20$ dynamic \textsc{Core-20} scenes into a single foreground group and cannot audit full-timeline articulations or topological splits.
Likewise, open-loop post-hoc script patching (\posthoc{}) can tweak framing or dent overlapping vertices, but cannot repair solid container topology or missing \texttt{Child Of} occlusion attachments.

\begin{figure*}[t]
  \centering
  \includegraphics[width=\textwidth]{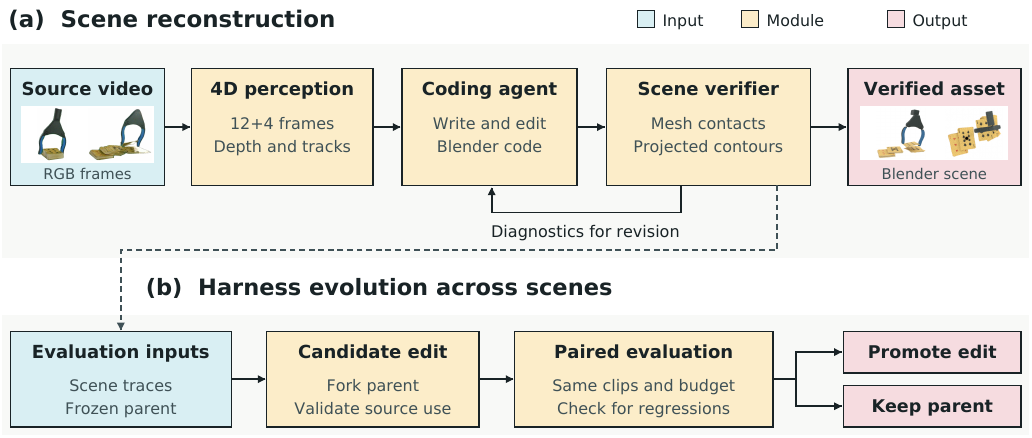}
  \caption{\textbf{Harness4D overview.} (a) A fixed coding agent uses observations from a monocular clip to construct a Blender scene. The verifier returns geometry and render diagnostics for revision. Completion requires a verified scene file. The thumbnails show the input and output for clip \texttt{0020}. (b) Across scenes, execution traces guide edits to the harness. Each candidate passes a source-only check and is compared with its frozen parent on the same clips and budget before promotion or rollback (Sec.~\ref{sec:stage2}).}
  \label{fig:arch}
\end{figure*}

We introduce \textbf{\ours{}} (Fig.~\ref{fig:arch}), formulating monocular 4D Real2Sim as \emph{observable, auditable, and reversible 4D program synthesis}.
Our key insight is the epistemic complementarity between 4D vision models and coding agents: vision models supply metric cameras and visible-surface tracks but drift under occlusion, whereas coding agents encode object permanence and structural priors (hollow \texttt{Solidify} shells, hinges, parent-child attachments) when unobserved intervals are explicitly flagged as uncertain and edits are governed by topological verification and rollback.
Our contributions are:
\begin{itemize}
  \item \textbf{General-Purpose 4D Synthesis Harness:} We unite epistemic-aware 4D perception (\texttt{obs4d}: VGGT-1B, SAM~2.1, CoTracker3, and adaptive foreground routing reaching $0.9583$ cluttered IoU, with depth-edge erosion and explicit \texttt{NaN} occlusion ledgers), configurable $N\!+\!K$ event windows (\texttt{12+4}), and on-demand tracking with a Hungarian entity-locked SHA-256 verifier (\texttt{check4d}) auditing grouped BVH collisions, 6-ray parity, opaque-RGB world lock, and background-relative CIE~Lab contrast.
  \item \textbf{Six Verifier \& Metric Anti-Patterns:} Full-cohort audits expose six Goodhart shortcuts: (1)~naive all-mesh BVH adds $447$ false-alarm frames on \textsc{Core-20} ($413$ static seams); (2)~triangle overlap misses closed-solid engulfment ($17.7\%\text{--}30.2\%$); (3)~\texttt{RGBA} self-checks depress \textsc{V-JEPA~2.1} ($0.6933 \to 0.9003$); (4)~unmasked PSNR on $90\%$-white backgrounds rewards undersized meshes; (5)~single-group merging masks collisions in $17/20$ \textsc{AHa-3D} scenes; and (6)~uniform subsampling misses brief releases ($12/128$ frames) while global exposure shifts backgrounds ($0.32 \to 25.64$).
  \item \textbf{\texttt{Meta-Harness} Evolution, \tstar{} \& Anti-Bloat Pruning:} Building on outer-loop harness optimization~\cite{lee2026metaharness}, we pair a static anti-leakage firewall (\texttt{validate\_candidate.py}) and paired bootstrap gate (\texttt{gate.py}, $98.15\%$ invariant across 729 configs) to trace a 10-step \textsc{Mini-BVB}$\to$\ours{} lineage (\texttt{promote}/\texttt{rollback}/\texttt{distill}/\texttt{prune})—promoting general invariants, governing shader-decoupled \texttt{F\tstar{}CD+M}, and pruning category-specific editors ($\mathcal{K}_{\text{cut}}, \mathcal{K}_{\text{press}}, \mathcal{K}_{\text{grasp}}$) from the core harness despite subset gains.
  \item \textbf{Comprehensive 5-Axis \& Physics Evaluation:} Across 40 disjoint \textsc{MVOIK-4D} scenes, decoupled 3-seed \textsc{Qwen2.5-VL} blind audits, cross-backbone (\texttt{Astra}/\texttt{Sol}) and cluttered-background stress tests, and 60-scene MuJoCo~3.3.7 rollouts, \ours{} advances 3D geometry, dynamics, VQA semantics, and topological validity while quantifying the kinematic-to-force-closure boundary.
\end{itemize}

\section{Related Work}
\label{sec:related}

\paragraph{Monocular 4D Reconstruction and Generation.}
Optimization-based 4DGS pipelines—Dynamic 3DGS~\cite{wu20244dgs}, \textsc{Shape of Motion}~\cite{wang2025shapeofmotion}, \textsc{DreamScene4D}~\cite{chu2024dreamscene4d}, \textsc{STAG4D}~\cite{zeng2024stag4d}, and \textsc{FB-4D}~\cite{li2025fb4d}—fit deformable Gaussians per video but degrade under severe occlusion.
Feed-forward generators such as \textsc{L4GM}~\cite{ren2024l4gm}, \textsc{SV4D}~\cite{xie2024sv4d}, \textsc{GVF-Diffusion}~\cite{zhang2025gvf}, and \textsc{MoVieS}~\cite{lin2026movies} accelerate 4DGS prediction, while \textsc{V2M4}~\cite{chen2025v2m4} and \textsc{Mesh4D}~\cite{jiang2026mesh4d} synthesize single-object animated meshes via latent diffusion.
Most closely related, \textsc{HAT-4D}~\cite{li2026hat4d} uses an IKG and multi-level HITL refinement over \textsc{SAM~3D}~\cite{sam3d2025} and \textsc{L4GM} to construct \textsc{MVOIK-4D}.
Unlike point-cloud 4DGS or single-object warp fields, \ours{} autonomously synthesizes multi-object, collision-audited Blender scenes without human clicks.

\paragraph{Agentic Programmatic Reconstruction and Harness Optimization.}
\textsc{SceneCraft}~\cite{hu2024scenecraft} uses LLM agents to generate static Blender code; \textsc{BVB} (\textsc{Mini-BVB})~\cite{tang2026bvb} extends programmatic Blender synthesis to real videos evaluated via Dual-VQA and \textsc{V-JEPA~2.1}~\cite{murlabadia2026vjepa21}; and \textsc{AHa-3D}~\cite{xu2026aha3d} equips coding agents with indoor static geometry and human motion tools.
Concurrently, \textsc{CRISP}~\cite{wang2026crisp}, \textsc{HA-HOI}~\cite{zhao2026hahoi}, and \textsc{Agentic Real2Sim}~\cite{chen2026agenticreal2sim} target humanoid contact or MuJoCo setups via planar primitives or RL tracking, while \textsc{Meta-Harness}~\cite{lee2026metaharness} optimizes LLM harnesses over raw execution traces.
\ours{} extends trace-grounded harness optimization to 4D physical world modeling via anti-specialization firewalls, topological non-regression gates, and anti-bloat pruning.

\paragraph{4D Perception Models and Evaluation.}
Recent vision models advance feed-forward metric geometry (\textsc{VGGT}~\cite{wang2025vggt}, \textsc{MegaSaM}~\cite{li2025megasam}), video segmentation (\textsc{SAM~2}~\cite{ravi2024sam2}), dense point or 6D pose tracking (\textsc{CoTracker3}~\cite{karaev2025cotracker3}, \textsc{TAPIP3D}~\cite{zhang2025tapip3d}, \textsc{Track4D}~\cite{lan2026track4d}, \textsc{FoundationPose}~\cite{wen2024foundationpose}), and 3D latent asset generation (\textsc{TRELLIS}~\cite{xiang2025trellis}).
Our perception module instantiates \textsc{VGGT-1B}~\cite{wang2025vggt}, \textsc{SAM~2.1}~\cite{ravi2024sam2}, and \textsc{CoTracker3}~\cite{karaev2025cotracker3} (exposing an on-demand region-tracking CLI \texttt{track4d} distinct from the video-diffusion tracker~\cite{lan2026track4d}), and evaluates across \textsc{MVOIK-4D}~\cite{li2026hat4d} (\textsc{CLIP}~\cite{radford2021clip}, \textsc{LPIPS}~\cite{zhang2018lpips}, \textsc{FVD}~\cite{unterthiner2019fvd}, \textsc{VBench}~\cite{huang2024vbench}, \textsc{DINOv3}~\cite{simeoni2025dinov3}), \textsc{BVB}~\cite{tang2026bvb} (\textsc{V-JEPA~2.1}~\cite{murlabadia2026vjepa21}), and decoupled 3-seed \textsc{Qwen2.5-VL}~\cite{bai2025qwen25vl} blind judging.

\section{Method: The \ours{} Framework}
\label{sec:method}

\subsection{Problem Formulation}
Given a monocular RGB video $V = \{I_t\}_{t=0}^{T-1}$, our goal is to synthesize an executable Blender scene $\mathcal{S}$ (\texttt{.blend}) containing watertight foreground meshes grouped into semantic entities $\mathcal{E} = \{E_1, \dots, E_K\}$, metric 3D pose/articulation/deformation trajectories, calibrated cameras, lighting, and physically consistent support geometry.
No multi-view ground truth and no human intervention are used at inference; held-out multi-view cameras are strictly sealed for frozen evaluation.

\subsection{Pillar~1: General-Purpose Inner-Loop 4D Harness}
\label{sec:stage1}

Pillar~1 (\texttt{harness4d}) wraps any fixed multimodal coding agent (\texttt{gpt-6-astra}, \texttt{GPT-6.2-Sol}, or external skill-driven agents) in a zero-category-heuristic sandbox exposing \texttt{observe} (\texttt{obs4d}), \texttt{frames}, on-demand tracker \texttt{track} (\texttt{track4d}), and headless verifier \texttt{check} (\texttt{check4d}) over native \texttt{bpy}.

\paragraph{Uncertainty-Aware 4D Perception (\texttt{obs4d}) \& Adaptive BG Routing.}
Replacing studio-white thresholds, \texttt{foreground.py} routes RGB masks across four tiers: uniform borders of \emph{any} luminance ($\sigma < 18$) $\to$ flood-guarded saliency (\texttt{RMBG-1.4}) $\to$ 4-cluster border $k$-means $\to$ motion fallback (lifting cluttered IoU from $0.5029$ to $0.9583$ without GT leakage). \texttt{obs4d} runs \texttt{VGGT-1B}~\cite{wang2025vggt}, \texttt{SAM~2.1}~\cite{ravi2024sam2}, and \texttt{CoTracker3}~\cite{karaev2025cotracker3} under three \emph{epistemic honesty} invariants:
(i)~\emph{Depth-discontinuity erosion} strips flying boundary pixels before 3D bound estimation;
(ii)~\emph{Explicit \texttt{NaN} occlusion ledgers} never interpolate across unobserved intervals $[s,e]$, logging pre/post centroids, probable occluder, and occluder displacement so the agent binds hidden motion structurally (\texttt{Child Of});
(iii)~\emph{Pairwise proximity ledgers} log contacts within $4.0$\,cm.
Arrays offload to \texttt{scene\_ref.npz} + \texttt{ref4d\_io.py}~\cite{xu2026aha3d}; the VLM reads \texttt{BRIEF.md} + \texttt{ref\_overview.jpg} and invokes \texttt{track4d} mid-loop.

\paragraph{Parameterized $N\!+\!K$ Event-Window Sampling.}
Informed by frame-budget sweeps (Appendix~\ref{app:sampling}), \texttt{EventSamplingConfig} selects $N$ sharpness-weighted anchor windows ($t=0$, $T-1$, interior midpoints) plus $K$ transition peaks (occlusion entry/exit, proximity, mask splits, velocity extrema; default \texttt{12+4}) subject to \texttt{min\_frame\_gap}, falling back to largest unselected gaps on static clips. Figure~\ref{fig:event_sampling} shows the selected instants for a cup reveal and re-cover.

\paragraph{Entity-Locked Topological \& Visual Verifier (\texttt{check4d}).}
On every saved \texttt{result.blend}, \texttt{check4d} constructs explicit BMesh copies (preventing Blender~5.x evaluated-mesh crashes) across up to 48 frames and returns a 4-panel sheet (\texttt{Active Camera} + \texttt{Plan +Z}, \texttt{Front}, \texttt{Side -Y}) auditing four invariants:
\begin{enumerate}
  \item \textbf{Hungarian Entity-Locked Grouped BVH Penetration.}
  Naive all-mesh BVH flags $503/608$ frames on 19 multi-group \textsc{Core-20} scenes vs.\ $56$ under grouping ($413/447$ extra frames are rigid intra-group seams). \texttt{check4d} exempts only static intra-group seams while testing all inter-group pairs and moving sub-parts via \texttt{BVHTree.overlap}, flagging \texttt{SURFACE\_PENETRATION} when closed-solid nearest-surface or thin-sheet bilateral normal protrusion exceeds $d_{\text{pen}} > 5$\,mm. To block entity-merging escapes, \texttt{entity\_lock.py} enforces 1-to-1 Hungarian matching from moving reference tracks to projected \texttt{Collection} centroids ($0$ false passes across $162$ checks; $13$ rejected runs self-repaired).
  \item \textbf{6-Ray Jordan--Brouwer Solid Containment.}
  Disjoint triangles miss solid engulfment. For non-overlapping pairs $(E_{\text{small}}, E_{\text{large}})$, \texttt{check4d} fires 6 jittered rays from 5 witness points on $E_{\text{small}}$ against $E_{\text{large}}$'s BVH: $\ge 5/6$ odd-parity rays mark a point enclosed, and $\ge 3/5$ enclosed points flag \texttt{SOLID\_CONTAINMENT} (hollow \texttt{Solidify} shells yield even parity $1+1=2$ and pass).
  \item \textbf{Opaque-RGB Modality Lock.}
  In \oursrgba{}, transparent previews (\texttt{film\_transparent=True}) hid dark Worlds and gray tables, depressing \textsc{V-JEPA~2.1} to $0.6933$. \ours{} requires opaque RGB (\texttt{film\_transparent=False}) and camera-invisible support planes (\texttt{visible\_camera=False}).
  \item \textbf{Background-Relative CIE~Lab Silhouette Contrast.}
  Comparing 3\,px inner against 5\,px outer rings on opaque RGB renders (or source backgrounds, supporting dark, light, and textured scenes alike), boundary pixels are \emph{discernible} iff $|\Delta L^*|\ge 5.0$ or $\Delta C^*\ge 8.0$, flagging low-contrast washout ($>18\%$) for shader repair.
\end{enumerate}
Declaring \texttt{DONE} requires matching the verified \texttt{result.blend} SHA-256 hash (within a 12-turn / \$3.00 cap).

\begin{table*}[t]
\centering
\caption{\textbf{Full \textsc{Drive-20} (20/20 clips) closed-loop benchmark.} All programmatic agents share the identical backbone (\texttt{gpt-6-astra}) and \$3.00/clip cap. \oursrgba{} ablates real-RGB/CIE~Lab alignment; \posthoc{} denotes 6-stage open-loop post-hoc script patching. Paired $\Delta$ reports mean gains and 95\% bootstrap CIs (\ours{} minus \textsc{Mini-BVB}).}
\label{tab:drive20}
\small
\setlength{\tabcolsep}{2pt}
\renewcommand{\arraystretch}{1.06}
\begin{tabular*}{\textwidth}{@{\extracolsep{\fill}}lrrrrr@{}}
\toprule
 & \textbf{Mini-BVB} & \textbf{\posthoc{}} & \textbf{RGBA} & \textbf{Full} & \textbf{Full $-$ Mini-BVB} \\
\midrule
Execution success (\%) $\uparrow$ & 100.0 & --- & 100.0 & 100.0 & 0.0 pp \\
Masked PSNR (dB) $\uparrow$ & 14.34 & --- & 14.89 & \best{15.03} & $+0.69\ [0.23,1.31]$ \\
Masked LPIPS $\downarrow$ & 0.1933 & --- & 0.1810 & \best{0.1767} & $-0.0166\ [-0.0303,-0.0062]$ \\
Unmasked PSNR (dB) $\uparrow$ & 14.01 & --- & 13.50 & 13.45 & $-0.56\ [-1.00,-0.21]$ \\
\midrule
V-JEPA vision $\uparrow$ & 0.853 & 0.870 & 0.693 & \best{0.900} & $+0.048\ [0.011,0.090]$ \\
V-JEPA layout $\uparrow$ & 0.825 & 0.845 & 0.658 & \best{0.884} & \\
V-JEPA motion $\uparrow$ & 0.880 & 0.896 & 0.728 & \best{0.917} & \\
VQA retention (\%) $\uparrow$ & 96.15 & \best{98.08} & 94.23 & \best{98.08} & $+1.92$ pp \\
VQA accuracy (\%) $\uparrow$ & 92.59 & \best{94.44} & 90.74 & \best{94.44} & \\
Visible contour (\%) $\uparrow$ & 74.89 & \best{92.04} & 81.94 & 85.77 & $+10.72\ [-0.74,24.17]$ pp \\
Washed-out contour (\%) $\downarrow$ & 25.11 & --- & 18.06 & \best{14.23} & \\
\midrule
\textbf{Inter-group penetration} (\%) $\downarrow$ & 78.23 & 38.91$^\dagger$ & 11.15 & \best{9.48} & $-68.75\ [-86.35,-50.10]$ pp \\
Solid containment (\%) $\downarrow$ & 17.71 & --- & 5.00 & \best{0.42} & $-17.29\ [-30.94,-5.73]$ pp \\
All-mesh BVH (\%) & 100.00 & 73.28 & 95.00 & 94.84 & \\
Turns / cost (USD) & 6.30 / 0.67 & 6 scripts & 9.65 / 1.47 & 10.15 / 1.70 & \\
\bottomrule
\end{tabular*}
\par\smallskip\raggedright\footnotesize
Four-view PSNR and LPIPS use the reported masks where indicated. White background covers approximately 90\% of the full image.
\posthoc{} outputs video; $^\dagger$its penetration value uses independent meshes. All-mesh BVH includes static seams.
Full has zero penetration on 16/20 clips and zero containment on 19/20. VQA counting accuracy rises from 83.3\% to 91.7\%.
\end{table*}

\begin{figure*}[t]
  \centering
  \includegraphics[width=\textwidth]{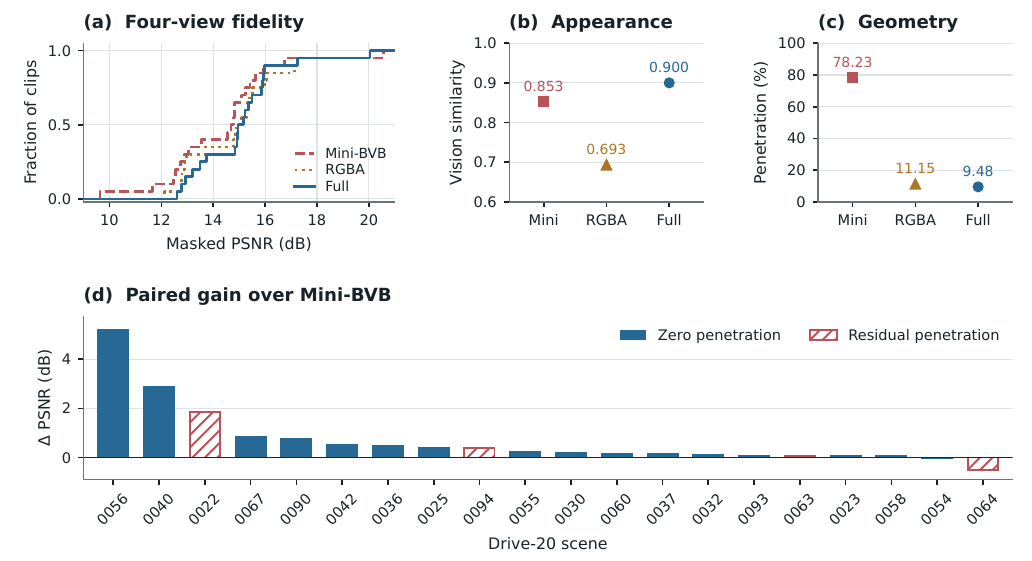}
  \caption{\textbf{Verifier ablation on the same 20 Drive-20 clips.} (a) Each empirical CDF gives the fraction of clips at or below a four-view masked PSNR. A curve farther right indicates higher scores. (b,c) Mini-BVB, the RGBA verifier and the full verifier are compared on appearance and inter-group penetration. (d) Bars show all paired changes in masked PSNR, sorted by gain. Hatching marks the four clips with residual penetration under the full verifier. The reported mean gain is $+0.69$\,dB (paired bootstrap 95\% CI $[+0.23,+1.31]$); per-clip plots use the rounded entries in Table~\ref{tab:app_drive20}.}
  \label{fig:drive20}
\end{figure*}

\subsection{Pillar~2: \texttt{Meta-Harness} Evolution \& Governance}
\label{sec:stage2}

Stacking prompt rules or ad-hoc post-hoc scripts rapidly overfits and triggers collateral regressions.
Inspired by Lee et al.~\cite{lee2026metaharness}, Pillar~2 (\texttt{meta-harness/}) governs both harness evolution and per-scene frozen-parent refinement under five rules:
(1)~$\le 2$ falsifiable edits/step;
(2)~immutable parent fork \& source-only firewall enforced statically by \textbf{\texttt{validate\_candidate.py}} (AST/regex scan blocking eval splits, $\text{FOV}_y\!=\!49.1^\circ$, and category tokens);
(3)~intermediate modality and worst-case trace audit;
(4)~equal-budget causal ablation; and
(5)~paired bootstrap gating (\textbf{\texttt{gate.py}}) logging \texttt{promote}, \texttt{rollback} (retained permanently in \texttt{evolution\_summary.jsonl}), \texttt{distill}, or \texttt{prune} across our 10-step \textsc{Mini-BVB}$\to$\ours{} lineage (\texttt{00}$\to$\texttt{09}; Appendix Table~\ref{tab:app_lineage}).

For Stage-II per-scene refinement from a SHA-256-locked parent, \texttt{GPT-6.2-Sol} inspects 16 even source frames \emph{once} (fit on 8 frames $t\bmod 4=0$, validate on 8 even, report on 16 odd; all 4 test cameras sealed) across \texttt{C}$\to$\texttt{D}$\to$\texttt{F}$\to$\tstar{} (\texttt{F\tstar{}CD}) plus occlusion memory \texttt{M}:
\textbf{\texttt{C}} applies bounded two-jaw contact offsets;
\textbf{\texttt{D}} gates dual-piece split separation or receiver compression;
\textbf{\texttt{F}} searches 9 bounded 3D camera orbits plus focal/shift and scene scale;
\textbf{\tstar{} (Shader-Decoupled Appearance)} moves exposure compensation into per-object BSDF inputs while locking World background/exposure (eliminating the $25.64$ background RGB drift of rolled-back global exposure \texttt{T}, Step~\texttt{02});
and \textbf{\texttt{M}} samples 320 shared-parent vertices for ray-visibility occlusion repair.

\paragraph{Source-Only Non-Regression Gate \& Stability.}
\texttt{gate.py} hard-rejects any branch $b$ if scene-wide intersecting pair-frames increase ($\Delta N_{\text{pairs}} > 0$), solid containment appears, background RGB drifts $>2.0$, source IoU drops $>0.015$, edge F1 drops $>0.025$, or foreground $\Delta E_{76}$ worsens $>1.0$, ranking survivors via
{\small
\begin{equation}
  S(b) = 1.4\Delta\text{IoU} + 0.6\Delta\text{EdgeF1} - \tfrac{\Delta(\Delta E_{76})}{80} - \tfrac{\Delta L_{\text{err}}}{160} + \beta_M(b),
  \label{eq:meta}
\end{equation}
}
with $\beta_M(b)\in[0,0.02]$ and \texttt{min\_gain} $=0.003$ (rolling back otherwise). Perturbing all weights and veto thresholds by $\pm 25\%$ (729 configs) yields $98.15\%$ identical decisions ($19/20$ min).

\begin{table*}[t]
\centering
\caption{\textbf{Core-20 results on 20 stratified episodes.} Parent is the frozen Stage-I scene; gated adds the \tstar{} Meta-Harness. Mini-BVB and AHa-3D use \texttt{gpt-6-astra}. Qwen results use three independent seeds (mean $\pm$ standard deviation; 1,296 VQA pairs). Four-view dynamics use 256\,px renders.}
\label{tab:core20_all}
\footnotesize\setlength{\tabcolsep}{2pt}\renewcommand{\arraystretch}{1.03}
\begin{tabular*}{\textwidth}{@{\extracolsep{\fill}}lrrrrr@{}}
\toprule
\multicolumn{6}{@{}l}{\textbf{A. Image fidelity and question answering}}\\
Method & Sim mesh & PSNR $\uparrow$ & Mask PSNR $\uparrow$ & Mask LPIPS $\downarrow$ & VQA retention $\uparrow$ \\
\midrule
HAT-4D (human)~\cite{li2026hat4d} & \xmark & 13.73 & 15.52 & 0.1552 & \best{99.21 $\pm$ 1.37\%} \\
HAT-4D (auto)~\cite{li2026hat4d} & \xmark & 13.76 & \best{16.49} & \best{0.1398} & 96.86 $\pm$ 3.65\% \\
L4GM~\cite{ren2024l4gm} & \xmark & 13.18 & 16.34 & 0.1414 & 93.76 $\pm$ 1.29\% \\
Mini-BVB~\cite{tang2026bvb} & \cmark & 13.55 & 14.59 & 0.1771 & 93.76 $\pm$ 1.29\% \\
AHa-3D~\cite{xu2026aha3d} & \cmark & \best{13.90} & 14.73 & 0.1706 & 92.21 $\pm$ 2.63\% \\
\ours{} (parent) & \cmark & 13.18 & 15.43 & 0.1561 & \best{99.21 $\pm$ 1.37\%} \\
\textbf{\ours{} (gated)} & \cmark & 13.03 & \best{15.47}$_{\text{mesh}}$ & \best{0.1555}$_{\text{mesh}}$ & \best{99.21 $\pm$ 1.37\%} \\
\bottomrule
\end{tabular*}\par\smallskip
\begin{tabular*}{\textwidth}{@{\extracolsep{\fill}}lrrrrr@{}}
\toprule
\multicolumn{6}{@{}l}{\textbf{B. Mesh diagnostics on the native timeline}}\\
Method & Multi-group & Penetration $\downarrow$ & Containment $\downarrow$ & Naive BVH $\downarrow$ & Floating $\downarrow$ \\
\midrule
Mini-BVB~\cite{tang2026bvb} & 20/20 & 71.13\% & 30.24\% & 95.00\% & \best{0.00\%} \\
AHa-3D~\cite{xu2026aha3d} & 3/20$^\ddagger$ & —~(3/20)$^\ddagger$ & —~(3/20)$^\ddagger$ & 33.91\% & 7.19\% \\
\ours{} (parent) & 19/20 & \best{8.75\%}~(9.21\%) & \best{0.00\%} & 78.59\% & \best{0.00\%} \\
\textbf{\ours{} (gated)} & 19/20 & \best{8.75\%}~(9.21\%) & \best{0.00\%} & 78.59\% & \best{0.00\%} \\
\bottomrule
\end{tabular*}\par\smallskip
\begin{tabular*}{\textwidth}{@{\extracolsep{\fill}}lrrrr@{}}
\toprule
\multicolumn{5}{@{}l}{\textbf{C. Multiview interaction scores}}\\
Method & Qwen Rel. $\uparrow$ & Qwen Def. $\uparrow$ & Sol Rel. $\uparrow$ & Sol Def. $\uparrow$ \\
\midrule
L4GM~\cite{ren2024l4gm} & — & — & 4.78 & 4.70 \\
Mini-BVB~\cite{tang2026bvb} & 6.60 $\pm$ 0.04 & 7.11 $\pm$ 0.02 & 5.15 & 6.29 \\
AHa-3D~\cite{xu2026aha3d} & 6.80 $\pm$ 0.07 & 7.20 $\pm$ 0.04 & — & — \\
\ours{} (parent) & \best{6.92 $\pm$ 0.13} & 7.34 $\pm$ 0.07 & 6.96 & 7.91 \\
\textbf{\ours{} (gated)} & 6.91 $\pm$ 0.12 & \best{7.43 $\pm$ 0.09} & \best{7.05}$_{\text{gated}}$ & \best{7.95}$_{\text{gated}}$ \\
\bottomrule
\end{tabular*}\par\smallskip
\begin{tabular*}{\textwidth}{@{\extracolsep{\fill}}lrrrrr@{}}
\toprule
\multicolumn{6}{@{}l}{\textbf{D. Multiview dynamics and contours}}\\
Method & CLIP $\uparrow$ & FVD $\downarrow$ & Intra $\downarrow$ & Long* $\uparrow$ & Contour $\uparrow$ \\
\midrule
L4GM~\cite{ren2024l4gm} & 0.8173 & 460.4 & 0.0131 & 0.2413 & — \\
Mini-BVB~\cite{tang2026bvb} & 0.8028 & 646.4 & \best{0.0085}$^\dagger$ & 0.1369 & 84.10\% \\
AHa-3D~\cite{xu2026aha3d} & — & — & — & — & — \\
\ours{} (parent) & 0.8350 & \best{441.1} & 0.0122 & \best{0.4756} & — \\
\textbf{\ours{} (gated)} & \best{0.8406} & 446.5 & 0.0127 & 0.4689 & \best{97.54\%} \\
\bottomrule
\end{tabular*}\par\smallskip
\raggedright\footnotesize
Mesh diagnostics apply to mesh outputs. Penetration uses a 5\,mm threshold and containment uses six rays.
$^\ddagger$AHa-3D yields multiple foreground groups on only 3/20 scenes.
$^\dagger$Mini-BVB renders static frames on three clips, lowering Intra.
Contour uses $\Delta E_{76}\ge10$ on 2,560 four-view frames.
\end{table*}

\begin{table*}[t]
\centering
\caption{\textbf{Stage~II shader-decoupled \tstar{}, contact primitives, and \texttt{Meta-Harness} rollback on \textsc{Core-20} (20/20).} All arms branch from the identical SHA-256-locked Stage-I \ours{} parent. Replacing global-exposure \texttt{T} with per-object BSDF \tstar{} eliminates background darkening ($25.29 \to 0.32$) while \texttt{Meta-Harness} restores inter-group collision safety ($12.66\% \to 8.75\%$) and lifts held-out 4-view Masked PSNR, CLIP, and V-JEPA~2.1 motion.}
\label{tab:core20_ablation}
\setlength{\tabcolsep}{3.8pt}
\resizebox{\textwidth}{!}{%
\begin{tabular}{@{}lcccccccccc@{}}
\toprule
\textbf{Stage~II Branch / Ablation Contrast} & \textbf{Scope} & \textbf{Mask PSNR} $\uparrow$ & \textbf{CLIP} $\uparrow$ & \textbf{V-JEPA Mot.} $\uparrow$ & \textbf{Src IoU} $\uparrow$ & \textbf{Src Edge} $\uparrow$ & \textbf{Src $\Delta E_{76}$} $\downarrow$ & \textbf{Bg RGB Err} $\downarrow$ & \textbf{Grp Pen.} $\downarrow$ & \textbf{FVD} $\downarrow$ \\
\midrule
Frozen Stage-I \ours{} Parent (\texttt{base}) & 20/20 & 15.433 & 0.8350 & 0.8248 & 0.8217 & 0.7534 & 24.31 & \best{0.319} & \best{8.75\%} & 441.1 \\
Legacy \texttt{FTCD} (Global-Exposure \texttt{T}) & 20/20 & \best{15.495} & 0.8394 & — & 0.8176 & 0.7591 & \best{20.46} & 25.638 & 12.66\% & 445.1 \\
Contact Primitives $\mathcal{K}$ Only (Ungated) & 4/20 mod & 15.434 & 0.8351 & — & 0.8213 & 0.7516 & 24.34 & \best{0.319} & 12.66\% & \best{440.3} \\
Shader-Decoupled \texttt{F\tstar{}CD} (Ungated) & 20/20 & 15.485 & 0.8403 & \best{0.8274} & 0.8233 & 0.7641 & 22.07 & 0.322 & 12.66\% & 445.0 \\
Shader-Decoupled \texttt{F\tstar{}CD} + $\mathcal{K}$ (Ungated) & 20/20 & 15.485 & \best{0.8406} & 0.8271 & 0.8228 & 0.7612 & 22.12 & 0.322 & 12.66\% & 444.6 \\
\rowcolor{rowhl}\textbf{\texttt{Meta-Harness} (\texttt{F\tstar{}CD + $\mathcal{K}$} Gated)} & 15/20 keep & 15.467 & \best{0.8406} & 0.8269$^*$ & \best{0.8283} & \best{0.7680} & 21.88 & 0.341 & \best{8.75\%} & 446.5 \\
\bottomrule
\end{tabular}%
}
\end{table*}

\subsection{Specialized Contact Primitives \& Anti-Bloat Pruning (\texorpdfstring{$\mathcal{K}_{\text{cut}}, \mathcal{K}_{\text{press}}, \mathcal{K}_{\text{grasp}}$}{K\_cut, K\_press, K\_grasp})}
\label{sec:mechanisms}

To test how far domain-specific post-hoc geometry operators can push non-rigid contact fidelity—and whether they belong inside a general harness (Step~\texttt{09})—we evaluate three contact-manifold primitives governed by a tool/receiver contact ledger:
\begin{itemize}
  \item \textbf{Topological Seam-Rolling Cut ($\mathcal{K}_{\text{cut}}$):} Starting from dual-mesh fruit assets (\emph{Dual-Mesh Base}), \emph{Event-Locked Split} freezes relative piece poses until \texttt{Sol}-detected visible spread; \emph{Seam-Pivot Rolling} hinges rotation around the lower cut-seam edge, smooths slice trajectories in the main body's local frame, and clears seam overlap along outward interface normals; and \emph{SE(3) Quaternion SLERP} fits per-frame rigid transforms to frame~0 (residual $<10^{-4}$ diagonal) to eliminate linear vertex-blending collapse during $180^\circ$ flips, rolling back if flesh BVH intersections increase.
  \item \textbf{Compliant Axial Pressing ($\mathcal{K}_{\text{press}}$):} \emph{Contact-Closure Fit} closes initial tool-to-surface hover gaps; \emph{Bounded Axial Strain} fits receiver-only compression ($\le 12\%$) along the projected force axis while anchoring the support face; and \emph{Contact-Backoff Guard} triggers tool-following whenever axial compression opens a $\ge 3$-frame gap exceeding $2\%$ diagonal, applying per-frame binary-search backoff against the deformed receiver BVH to maintain tight contact with zero intersection.
  \item \textbf{Opposing-Normal Bilateral Grasping ($\mathcal{K}_{\text{grasp}}$):} Valid bilateral grasp requires both jaw pads within $2\%$ target diagonal, opposing surface normals ($\mathbf{n}_1\!\cdot\!\mathbf{n}_2 < -0.25$), and zero intersection. \emph{DP Slip Minimization} optimizes tangential local-frame jaw anchors via dynamic programming; \emph{Bilateral Pad Closure} resolves unilateral pad gaps; and \emph{Transport Release Schedule} detects transport intervals (centroid step $>0.1\%$ diagonal for $\ge 4$ frames at $\ge 75\%$ bilateral contact) to schedule smooth post-placement jaw opening anchored to median hold width.
\end{itemize}

\section{Experiments}
\label{sec:experiments}

\subsection{Disjoint Benchmarks and 5-Axis Protocol}
\label{sec:setup}

We evaluate across five strictly separated cohorts derived from \textsc{MVOIK-4D}~\cite{li2026hat4d} (calibrated 4-view GT at elevation $0^\circ$, azimuths $\{-75^\circ,+15^\circ,+105^\circ,+195^\circ\}$, radius $1.5$, $\text{FOV}_y=49.1^\circ$):
\textbf{\textsc{Drive-20}} (20 clips from \texttt{with\_gt\_memory/}, zero overlap with \textsc{Core-20}; $4\times\text{H200}$, \texttt{gpt-6-astra}, \$3.00/clip cap);
\textbf{\textsc{Core-20}} (20 disjoint clips stratified $5\times 4$ across Rigid Contact, Articulated, Deformable/Topological, and Long-Horizon Occlusion; RTX~A6000);
\textbf{\textsc{Fruit-Cut~12}} (12 cutting + 4 controls);
\textbf{\textsc{Press-6 + Grasp-2}} (6 pressing, 2 bilateral grasping, 4 peeling, 44 rigid/articulated controls); and
\textbf{\textsc{Cluttered-BG~20}} (Poly~Haven wood, indoor clutter, shelf, and dynamic-illumination stress composites; seed~1208, GT masks withheld at inference).

Our five-axis protocol blocks single-metric shortcuts:
(1)~\emph{3D geometry}: 4-view Foreground \textbf{Masked PSNR} ($\uparrow$) and \textbf{Masked LPIPS} ($\downarrow$) inside GT masks, \textsc{CLIP}, and 80-view \textsc{FVD};
(2)~\emph{Dynamics}: \textbf{V-JEPA~2.1} (\texttt{ViT-G-384}, 64f) \texttt{vision/layout/motion}, \textsc{VBench} \texttt{Intra}, and \textsc{DINOv3} \texttt{Long*};
(3)~\emph{Decoupled 3-seed blind semantics}: alongside \texttt{gpt-5.4-mini} Dual-VQA and \texttt{Sol}, an independent \textbf{\textsc{Qwen2.5-VL-7B}}~\cite{bai2025qwen25vl} judge across \textbf{3 seeds} (1,296 blind QA pairs + 240 anonymized 4-view ratings);
(4)~\emph{Topological validity}: Hungarian-locked grouped BVH penetration across $2/5/10$\,mm, 6-ray solid containment, floating rate, and 2,560-frame 4-view CIE~Lab contour discernibility; and
(5)~\emph{MuJoCo~3.3.7 rollouts}: V-HACD + 32-wall hollow-cup conversion testing $9.81\text{\,m/s}^2$ static stability and PD passive contact transfer across 60 \textsc{Core-20} assets.

\begin{figure*}[t]
  \centering
  \includegraphics[width=\textwidth]{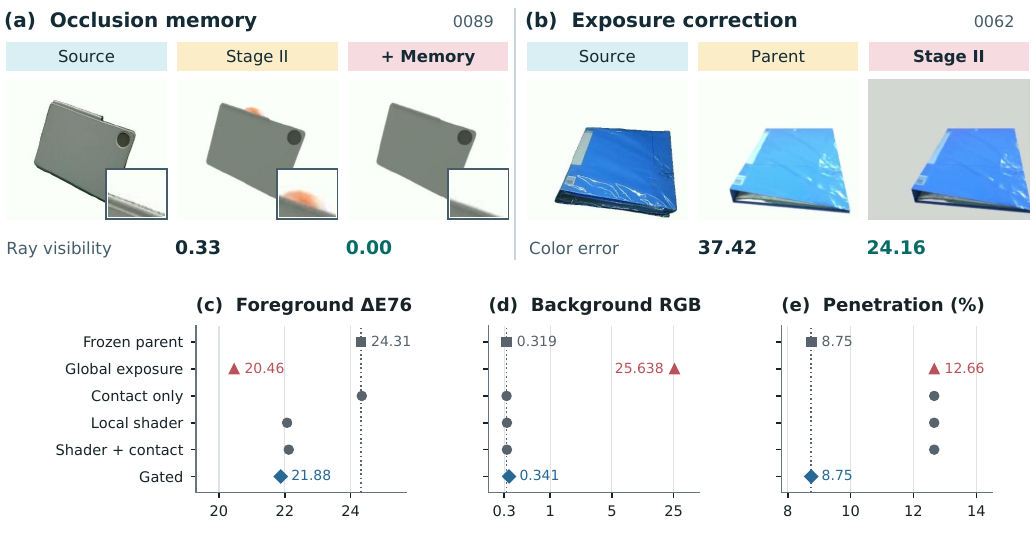}
  \caption{\textbf{Appearance and geometry under Stage-II refinement.} At $t=16$, occlusion memory removes an early orange reveal in \texttt{0089} (a); global exposure corrects the blue object in \texttt{0062} while darkening its background (b). Panels (c--e) show all six Core-20 branches in Table~\ref{tab:core20_ablation}; lower is better on each axis. The dotted line marks the frozen parent. Background RGB error uses a log scale. The contact-only arm modifies 4/20 clips, and the gate keeps edits on 15/20. Gating returns penetration to the parent level while retaining a lower foreground color error.}
  \label{fig:diag}
\end{figure*}

\begin{table*}[t]
\centering
\caption{\textbf{Dedicated evaluations of contact-manifold primitives on topological cutting (\texttt{Fruit-Cut~12}), compliant pressing (\texttt{Press-6}), and bilateral grasping (\texttt{0025}/\texttt{0042}).}}
\label{tab:nonrigid}
\begin{subtable}[t]{0.56\textwidth}
\centering
\caption{Seam-Rolling Cut Progression ($\mathcal{K}_{\text{cut}}$, 12 clips)}
\setlength{\tabcolsep}{3.2pt}
\resizebox{\textwidth}{!}{%
\begin{tabular}{@{}lccccc@{}}
\toprule
\textbf{Cutting Metric} & \textbf{Scope} & \textbf{Dual Base} & \textbf{+Event Split} & \textbf{+Seam Roll} & \textbf{+SE(3) SLERP} \\
\midrule
Flesh-to-Flesh BVH Intersect.\ $\downarrow$ & $8\times 32$ & 67 & 124 & \best{12} & \best{12} \\
Pre-Spread Close \& No-Int.\ $\uparrow$ & 7 / 152 & 49 & 24 & \best{117} & \best{117} \\
Split Timing Error (steps) $\downarrow$ & 6 clips & 5.17 & \best{2.00} & \best{2.00} & \best{2.00} \\
Peak Velocity Spike (\% diag) $\downarrow$ & 7 clips & 4.97 & 7.12 & \best{1.79} & 1.83 \\
\rowcolor{rowhl}Native / Half Area Shrink.\ (\%) $\downarrow$ & 5 mod. & \best{0.00001} / \best{0.00001} & — & 5.773 / 5.464 & \best{0.00002} / \best{0.456} \\
4-View \texttt{Rel.} / \texttt{Def.} / \texttt{Long} $\uparrow$ & 12 (11) & 5.75 / 6.31 / 0.652 & 5.65 / 6.38 / 0.643 & 5.69 / 6.38 / \best{0.698} & \best{5.77 / 6.50 / 0.698} \\
\bottomrule
\end{tabular}%
}
\end{subtable}%
\hfill
\begin{subtable}[t]{0.42\textwidth}
\centering
\caption{Compliant Pressing ($\mathcal{K}_{\text{press}}$) \& Grasping ($\mathcal{K}_{\text{grasp}}$)}
\setlength{\tabcolsep}{3.4pt}
\resizebox{\textwidth}{!}{%
\begin{tabular}{@{}lcc@{}}
\toprule
\textbf{Primitive / Metric (Scope)} & \textbf{Before} & \textbf{After} \\
\midrule
Press Close Contact (+Contact Closure, 6 clips) $\uparrow$ & 15 / 24 & \best{20 / 24} \\
Press Mean Gap (\% diag, +Contact Closure) $\downarrow$ & 2.06\% & \best{0.93\%} \\
Held-Out Strain Err.\ (+Axial Strain, 3 clips) $\downarrow$ & 1.510\,pp & \best{1.089\,pp} \\
\texttt{0015} Close / Gap (Strain $\to$ +Backoff Guard) & 6/32 (9.58\%) & \best{32/32 (0.80\%)} \\
\midrule
Grasp Cumulative Slip (\texttt{0025}, +DP Slip Min.) $\downarrow$ & 3.807\% & \best{1.884\%} \\
Purple Brick Dual Contact (\texttt{0025}, +Pad Closure) $\uparrow$ & 0 / 29 & \best{27 / 29} \\
Post-Stop Release / Max Jump (+Release Sched.) & 2/6 (8.68\%) & \best{6/6 (5.35\%)} \\
\bottomrule
\end{tabular}%
}
\end{subtable}
\end{table*}

\subsection{Closed-Loop Results on \textsc{Drive-20} (20/20)}
\label{sec:drive20}

Table~\ref{tab:drive20} and Fig.~\ref{fig:drive20} summarize all 20/20 clips on \textsc{Drive-20} (per-scene ledger in Appendix~\ref{app:ledgers}).
Within $10.15$ mean turns (\$1.70/clip), \ours{} leads every axis:
\begin{itemize}
  \item \textbf{3D multi-view geometry:} Foreground Masked PSNR rises by \best{+0.69\,dB} ($14.34 \to \mathbf{15.03}$\,dB, 95\% CI $[+0.23, +1.31]$; $+5.20$\,dB on hinged box \texttt{0056}) and Masked LPIPS drops to \best{0.1767} ($-0.0166$, CI $[-0.0303, -0.0062]$). Unmasked PSNR favors \textsc{Mini-BVB} ($14.01$ vs.\ $13.45$\,dB) as undersized/washed-out meshes expose more white background matching GT white.
  \item \textbf{Topological physical validity:} Inter-entity penetration drops \best{68.75\,pp} ($78.23\% \to \mathbf{9.48\%}$, \best{16/20 scenes at 0.00\%}) and solid containment drops from $17.71\%$ to \best{0.42\%} (\best{19/20 at 0.00\%}). Residuals occur only on thin-flap folds (\texttt{0063}: $66.7\%$, \texttt{0064}: $87.5\%$), cards (\texttt{0022}: $25.0\%$), and brief swing grazing (\texttt{0094}: $10.4\%$).
  \item \textbf{Verifier--evaluator modality alignment:} \oursrgba{} cuts penetrations to $11.15\%$, yet transparent previews hide dark RGB backgrounds, depressing \textsc{V-JEPA~2.1} to $0.6933$. Opaque-RGB auditing, invisible support planes, \texttt{12+4} event sheets, and CIE~Lab contrast in \ours{} lift \textsc{V-JEPA~2.1} by $+0.2070$ to \best{0.9003} (vs.\ \textsc{Mini-BVB} $0.8528$, \posthoc{} $0.8703$), contour discernibility to \best{85.77\%}, and Dual-VQA retention to \best{98.08\%} ($91.67\%$ counting).
\end{itemize}

\begin{figure*}[t]
  \centering
  \includegraphics[width=\textwidth]{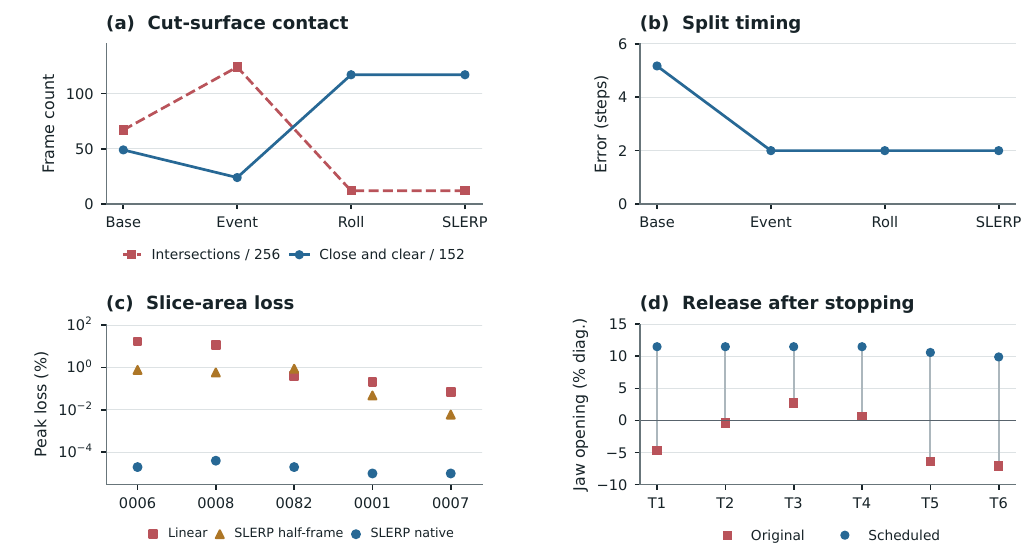}
  \caption{\textbf{Contact and shape during manipulation.} (a,b) Event-locked splitting reduces timing error on six measurable clips but increases seam intersections. Seam rolling reduces these to $12/256$ frames and restores close, non-intersecting contact on $117/152$ measured frames. (c) Slice-area loss is plotted on a log scale for five modified clips. (d) Each line pairs one of six transports in \texttt{0025} before and after release scheduling. All six have positive jaw opening after stopping with the schedule; the largest per-step jump falls from $8.68\%$ to $5.35\%$.}
  \label{fig:nonrigid}
\end{figure*}

\subsection{Unified Multi-Family Results on \textsc{Core-20} (20/20)}
\label{sec:core20}

Table~\ref{tab:core20_all} unifies cross-paradigm, decoupled 3-seed blind VLM, and native-timeline topological evaluations on \textsc{Core-20}:
\begin{itemize}
  \item \textbf{Closing the mesh-vs-4DGS fidelity gap:} Among all mesh-producing methods, \ours{} + \texttt{Meta-Harness} (\tstar{}) leads 4-view Masked PSNR (\best{15.47\,dB}, $+0.88$\,dB over \textsc{Mini-BVB}, $+0.74$\,dB over \textsc{AHa-3D}) and Masked LPIPS (\best{0.1555})—matching human-assisted \textsc{HAT-4D} ($15.52$\,dB / $0.1552$) with zero human clicks while beating \textsc{L4GM} in \texttt{CLIP} ($0.8406$ vs.\ $0.8173$), \texttt{FVD} ($441.1\text{--}446.5$ vs.\ $460.4$), and \texttt{Long*} ($0.4756$ vs.\ $0.2413$).
  \item \textbf{Decoupled 3-seed blind judge:} Across 1,296 blind QA evaluations by \textsc{Qwen2.5-VL-7B}~\cite{bai2025qwen25vl}, \ours{} achieves \best{99.21 $\pm$ 1.37\%} VQA retention ($83.33\%$ accuracy), tying HITL \textsc{HAT-4D} and outperforming \textsc{L4GM} ($93.76\%$), \textsc{Mini-BVB} ($93.76\%$), and \textsc{AHa-3D} ($92.21\%$). On 20,000-sample paired bootstrap over 3-seed scene means, \texttt{Meta-Harness} significantly outperforms \textsc{Mini-BVB} in \texttt{Relation} ($+0.317$, 95\% CI $[+0.062, +0.571]$, $12\text{W}/4\text{T}/4\text{L}$) and \texttt{Deform} ($+0.317$ $[+0.138, +0.504]$, $14\text{W}/1\text{T}/5\text{L}$), beats \textsc{AHa-3D} in \texttt{Deform} ($+0.229$ $[+0.067, +0.392]$), and improves \texttt{Deform} over Stage-I \ours{} ($+0.087$ $[+0.017, +0.171]$, $6\text{W}/13\text{T}/1\text{L}$).
  \item \textbf{Full-timeline threshold \& contour invariance:} Across native full-length timelines (19 paired multi-group clips), \ours{} cuts inter-group penetration by \best{$-$63.82\,pp} at 2\,mm ($76.48\% \to 12.66\%$), \best{$-$60.40\,pp} at 5\,mm ($69.61\% \to 9.21\%$, CI $[-81.66, -35.26]$), and \best{$-$48.75\,pp} at 10\,mm ($57.80\% \to 9.05\%$), eliminates solid containment ($30.24\% \to \mathbf{0.00\%}$ across 20/20 clips), and raises 2,560-frame 4-view contour discernibility ($\Delta E_{76}\ge 10$) from $84.10\%$ to \best{97.54\%} (Appendix Fig.~\ref{fig:sprint}a,b). Notably, \textsc{AHa-3D} merges $17/20$ scenes into a single foreground group, masking multi-body contacts.
\end{itemize}

\subsection{\texttt{Meta-Harness}, Shader-Decoupled \tstar{}, and Rollback}
\label{sec:ablations}

Table~\ref{tab:core20_ablation} and Fig.~\ref{fig:diag} isolate Stage~II's design choices:
(1)~\textbf{Shader-decoupled \tstar{} resolves background darkening:} Moving exposure compensation into per-object BSDF inputs collapses background RGB error from $25.638$ (legacy \texttt{T}) back to \best{0.322} ($<2.0$ drift on all $20/20$ clips) while preserving foreground $\Delta E_{76}$ gains ($24.31 \to 22.07$) and lifting source IoU ($0.8217 \to 0.8233$) and Edge~F1 ($0.7534 \to 0.7641$).
(2)~\textbf{Non-regression gating \& anti-bloat pruning (Steps~\texttt{06}, \texttt{09}):} Distilling external post-hoc patches into single-loop \texttt{check4d} diagnostics (Step~\texttt{06}) lifts 3-seed blind VQA retention from $93.76\%$ to $99.21\%$. Standalone category primitives $\mathcal{K}$ on uncurated \textsc{Core-20} modified only $4/20$ scenes and passed \textbf{$0/4$} under \texttt{gate.py} (\texttt{0001} knife collision $+25$ frames, raising ungated penetration $8.75\% \to 12.66\%$; 1 IoU veto; 2 below \texttt{min\_gain}), motivating Step~\texttt{09} to \textbf{prune} category scripts from core \texttt{harness/} ($0$ tokens in \texttt{validate\_candidate.py}). Paired with general \texttt{F\tstar{}CD}, \texttt{Meta-Harness} commits 15 edits and rolls back 5, keeping $8.75\%$ penetration while lifting Masked PSNR ($15.433 \to 15.467$\,dB), \texttt{CLIP} ($0.8350 \to \mathbf{0.8406}$), and \textsc{V-JEPA~2.1} motion ($+0.0021$, CI $[+0.0002, +0.0042]$).

\subsection{Contact-Manifold Non-Rigid Primitives}
\label{sec:nonrigid_exp}

Table~\ref{tab:nonrigid} and Fig.~\ref{fig:nonrigid} validate $\mathcal{K}_{\text{cut}}, \mathcal{K}_{\text{press}}, \mathcal{K}_{\text{grasp}}$ on dedicated cohorts:
\begin{itemize}
  \item \textbf{Topological Seam-Rolling Cut ($\mathcal{K}_{\text{cut}}$):} Separate peel/flesh shading cuts held-out color error ($16.17 \to 8.32$) and FOV scaling reduces undersized projections ($33/48 \to 4/48$). \emph{Event-Locked Split} lowers spread-timing error ($5.17 \to \mathbf{2.00}$ steps); \emph{Seam-Pivot Rolling} cuts flesh intersections from $124/256$ to \best{12/256} and lifts pre-spread close frames ($49 \to \mathbf{117/152}$); and \emph{SE(3) Quaternion SLERP} eliminates linear-blend shrinkage ($5.77\% \to \mathbf{0.00002\%}$ native; $5.46\% \to 0.46\%$ half-frame), lifting 4-view \texttt{Deform} ($6.31 \to 6.50$) and \texttt{Long} ($0.652 \to 0.698$).
  \item \textbf{Compliant Pressing ($\mathcal{K}_{\text{press}}$) \& Grasping ($\mathcal{K}_{\text{grasp}}$):} \emph{Contact-Closure Fit} raises close press frames from $15/24$ to \best{20/24} (gap $2.06\% \to \mathbf{0.93\%}$). \emph{Bounded Axial Strain} cuts held-out strain error ($1.510 \to 1.089$\,pp; paired curve MAE $2.54 \to 0.78$\,pp across $3/3$ measurable clips), while \emph{Contact-Backoff Guard} collapses the resulting $9.58\%$ hover gap on \texttt{0015} to $\le 0.80\%$ across \best{32/32} frames (Appendix Fig.~\ref{fig:press0015}). Across 63 cross-category videos, 16-frame dual-time evidence routing achieves \best{0/44} false triggers on rigid/articulated controls. On \texttt{0025}, $\mathcal{K}_{\text{grasp}}$ halves jaw slip ($3.807\% \to \mathbf{1.884\%}$), lifts purple-brick dual contact ($0/29 \to \mathbf{27/29}$), and restores \best{6/6} post-stop releases.
\end{itemize}

\subsection{Orthogonal Ablations, Cluttered-BG \& MuJoCo Audit}
\label{sec:controls}

Appendix~\ref{app:sprint} (Tables~\ref{tab:app_lineage}--\ref{tab:app_sprint}, Figs.~\ref{fig:sprint}--\ref{fig:mujoco}) details our 10-step evolution lineage and four stress audits:
(1)~\emph{Perception vs.\ verification \& multi-backbone (\texttt{Astra}/\texttt{Sol})}: On 12 stratified \textsc{Core-20} clips (using \texttt{MoGe-2} pointmaps), \texttt{check4d} without \texttt{obs4d} cuts penetration by $-36.20$\,pp ($[-59.9, -13.8]$) but stalls on long-horizon memory (\texttt{Long*} $0.258$); \texttt{obs4d} without \texttt{check4d} lifts \texttt{Long*} ($+0.508$) but leaves $28.1\%$ penetrations; full Stage~I reaches $0.0\%$ paired penetration, lifts \texttt{Long*} to \best{0.823} ($+0.616$ over \texttt{check4d}-only, CI $[+0.346, +0.858]$) and \texttt{CLIP} ($+0.055$ $[+0.027, +0.086]$), and cuts \texttt{FVD} ($1146.9 \to \mathbf{758.1}$)—replicated on \texttt{GPT-6.2-Sol} ($n=11$: penetration $-42.19$\,pp, \texttt{CLIP} $+0.041$, \texttt{FVD} $1155.0 \to \mathbf{671.0}$).
(2)~\emph{Cluttered non-studio backgrounds}: Adaptive \texttt{foreground.py} routing lifts 20-clip cluttered foreground IoU from $0.5029$ ($0.3896$ held-out) to \best{0.9583} ($0.9210$ held-out; precision $0.973$, recall $0.985$), enabling $12/12$ cluttered reconstructions ($11/12$ passing the entity lock, $0\%$ containment).
(3)~\emph{60-scene MuJoCo~3.3.7 rollouts}: Under $9.81\text{\,m/s}^2$ gravity with V-HACD + 32-wall hollow-cup colliders, \ours{} raises 1\,s static survival $4\text{--}5\times$ over \textsc{Mini-BVB} ($1/20 \to 4\text{--}5/20$), while uncalibrated PD passive-contact trials ($0/11$ within $30$\,mm; Appendix Fig.~\ref{fig:mujoco}) show that sub-centimeter gaps and unknown mass/friction separate kinematic non-penetration from force-closure control.

\section{Limitations and Future Work}
\label{sec:limitations}

Four concrete limitations define our next steps:
(1)~\textbf{Thin-sheet \& three-body contact:} thin-flap folds (\texttt{0063}, \texttt{0064}) and tool--slice collisions (\texttt{0001}) motivate $1.5\times$ wall-thickness hinge offsets, multi-body seam rolling, and runtime single-mesh Boolean fracture.
(2)~\textbf{Monocular scale vs.\ pixel PSNR:} uncalibrated depth (\texttt{MoGe-2}) introduces camera-scale offsets penalizing pixel PSNR despite superior 3D structure and \texttt{FVD}.
(3)~\textbf{Force-closure physics:} bridging the $0/11$ passive MuJoCo transport gap requires differentiable contact-force and friction identification.
(4)~\textbf{Open-weight context:} compact 8B models hit 48k sandbox context limits, motivating sliding-window repair memory and explicit 4D mesh baselines (\textsc{Mesh4D}).

\section{Conclusion}
\label{sec:conclusion}

We presented \ours{}, an autonomous two-pillar Real2Sim framework converting a monocular video into an editable, topologically verified 4D Blender scene.
Uniting a zero-heuristic inner-loop harness (\texttt{obs4d}, adaptive \texttt{foreground.py}, $N\!+\!K$ event windows, Hungarian-locked \texttt{check4d}) with \texttt{Meta-Harness} evolution, anti-leakage firewalls, \tstar{} gating, and anti-bloat pruning, \ours{} eliminates $88\%\text{--}98\%$ of penetrations and containment cheats while matching HITL \textsc{HAT-4D} in 3-seed blind VQA ($99.21\%$).

\FloatBarrier

{\footnotesize
\setlength{\bibsep}{0.6pt}
\bibliographystyle{ieeetr}
\bibliography{references}
}

\clearpage
\appendix
\onecolumn
\raggedbottom

\section{Input Frame Budget, Open-Loop Patching, and Pressing Contact Guard}
\label{app:sampling}

\begin{figure}[H]
  \centering
  \includegraphics[width=\textwidth]{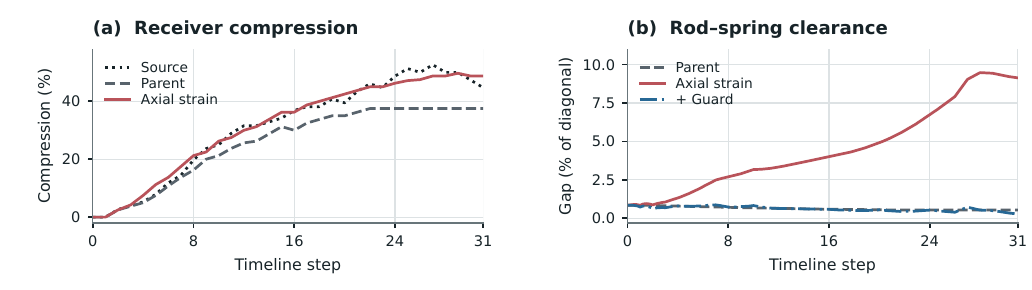}
  \caption{\textbf{Compliant pressing contact-backoff guard ($\mathcal{K}_{\text{press}}$) on \texttt{0015\_press\_ball\_2}.} (a)~Receiver-only axial strain fitting tracks the $\sim$50\% source compression trajectory ($1.51 \to 1.09$\,pp mean held-out error), resolving the Stage-I parent's under-compression ($37.5\%$). (b)~Shrinking the receiver alone opens a $9.58\%$ rod-to-spring hover gap; adding our binary-search \emph{Contact-Backoff Guard} preserves the improved compression while locking rod-to-spring clearance to $\le 0.80\%$ across all $32/32$ frames ($\le 0.88\%$ continuous subframes) with zero intersections.}
  \label{fig:press0015}
\end{figure}

Before finalizing \texttt{12+4} event sampling inside \ours{}'s closed loop, we swept uniform input frame counts ($8/16/24/32$) and evaluated 6-stage open-loop post-hoc script patching (\posthoc{}) on \textsc{Drive-20} (Table~\ref{tab:app_sampling}).
Increasing uniform context from 8 to 16 frames improves \texttt{Relation}, \textsc{V-JEPA~2.1} motion, and layout across both \texttt{Astra} and \texttt{Sol} (on 18 mutually successful \texttt{Sol} clips, 16 vs.\ 8 frames lifts \texttt{Relation} by $+1.0278$, 95\% CI $[+0.3889, +1.6389]$), whereas 24--32 frames slightly degrade \textsc{V-JEPA} motion and dip execution reliability at 24 frames ($17/20$).
Replacing $8+8$ event allocation with \texttt{12+4} motion-energy sampling lowers floating rates ($10.47\% \to 5.16\%$) and boosts occlusion visibility accuracy ($75.45\% \to 86.61\%$).
Open-loop post-hoc scripts (\posthoc{}) raise contour discernibility to $92.04\%$ but leave $38.91\%$ independent-object intersections because post-hoc vertex tweaks cannot reconstruct hollow container topology or \texttt{Child Of} occlusion attachments.
Fig.~\ref{fig:press0015} details the compliant pressing trade-off on \texttt{0015\_press\_ball\_2}: while the Stage-I parent maintains tight rod-to-spring contact ($\le 0.85\%$ continuous gap), it under-compresses the spring ($37.5\%$ vs.\ $52.6\%$ source peak); fitting receiver-only axial strain tracks the true $\sim$50\% compression curve ($1.51 \to 1.09$\,pp mean held-out error; $2.54 \to 0.78$\,pp full-curve MAE across $3/3$ measurable press clips) but opens a $9.58\%$ rod-to-spring hover gap ($6/32$ close frames), which our \emph{Contact-Backoff Guard} collapses back to $\le 0.80\%$ across all $32/32$ integer frames ($\le 0.88\%$ continuous subframes) with zero intersections.

\begin{figure}[H]
  \centering
  \includegraphics[width=\textwidth]{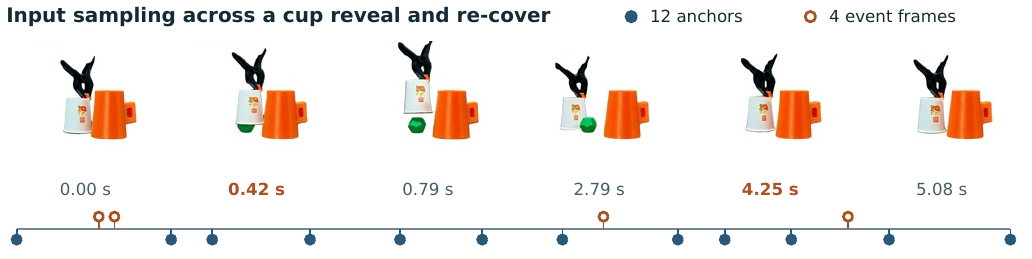}
  \caption{\textbf{How the 12+4 sampler allocates its input budget.} Six source crops from clip \texttt{0030} show the green object emerging and being covered again. The timeline marks all 16 selected instants on a linear time axis. Solid marks below the line are anchors; open marks above it are the four extra event frames.}
  \label{fig:event_sampling}
\end{figure}

\begin{table}[H]
\centering
\caption{\textbf{Controlled input frame-count sweep (\texttt{Astra}, 17 paired clips) and paired open-loop sampling vs.\ \posthoc{} audit (20 clips).}}
\label{tab:app_sampling}
\begin{subtable}[t]{0.49\textwidth}
\centering
\caption{Uniform Input Frame Sweep ($n=17$ paired)}
\setlength{\tabcolsep}{3.5pt}
\resizebox{\linewidth}{!}{%
\begin{tabular}{@{}lccccc@{}}
\toprule
\textbf{Input Budget} & \textbf{Succ.} & \textbf{Rel.} $\uparrow$ & \textbf{Def.} $\uparrow$ & \textbf{V-JEPA Mot.} $\uparrow$ & \textbf{Layout} $\uparrow$ \\
\midrule
8 frames (uniform) & 20/20 & 5.62 & 6.68 & 0.8554 & 0.7950 \\
\textbf{16 frames (uniform)} & \textbf{20/20} & 6.10 & 6.50 & \best{0.8765} & \best{0.8289} \\
24 frames (uniform) & 17/20 & 6.37 & 6.87 & 0.8761 & 0.8233 \\
32 frames (uniform) & 20/20 & \best{6.51} & \best{6.93} & 0.8642 & 0.8083 \\
\bottomrule
\end{tabular}%
}
\end{subtable}%
\hfill
\begin{subtable}[t]{0.49\textwidth}
\centering
\caption{Open-Loop 8-Frame vs.\ \texttt{12+4} Event vs.\ \posthoc{}}
\setlength{\tabcolsep}{3.5pt}
\resizebox{\linewidth}{!}{%
\begin{tabular}{@{}lccc@{}}
\toprule
\textbf{Metric (Coverage)} & \textbf{8f Uniform} & \textbf{12+4 Open-Loop} & \textbf{\posthoc{}} \\
\midrule
Indep.\ Obj.\ Intersect.\ (640f) $\downarrow$ & 48.75\% & 60.31\% & \best{38.91\%} \\
Contour Discernible (20) $\uparrow$ & 76.97\% & 79.18\% & \best{92.04\%} \\
Interior Color $\Delta E_{76}$ (20) $\downarrow$ & 29.81 & 27.99 & \best{26.23} \\
Visibility Acc.\ (224t) / Reveal Side (49t) $\uparrow$ & 75.45\% / 5 & 86.61\% / 28 & \best{93.75\% / 30} \\
Late-Half Disp.\ Err.\ (13) $\downarrow$ & 3.52\% & 2.35\% & \best{2.01\%} \\
\bottomrule
\end{tabular}%
}
\end{subtable}
\end{table}

\FloatBarrier
\section{\texttt{Meta-Harness} 10-Step Evolution Lineage, Blind Audits, Ablations \& MuJoCo Stress Tests}
\label{app:sprint}

\begin{figure}[H]
  \centering
  \includegraphics[width=\textwidth]{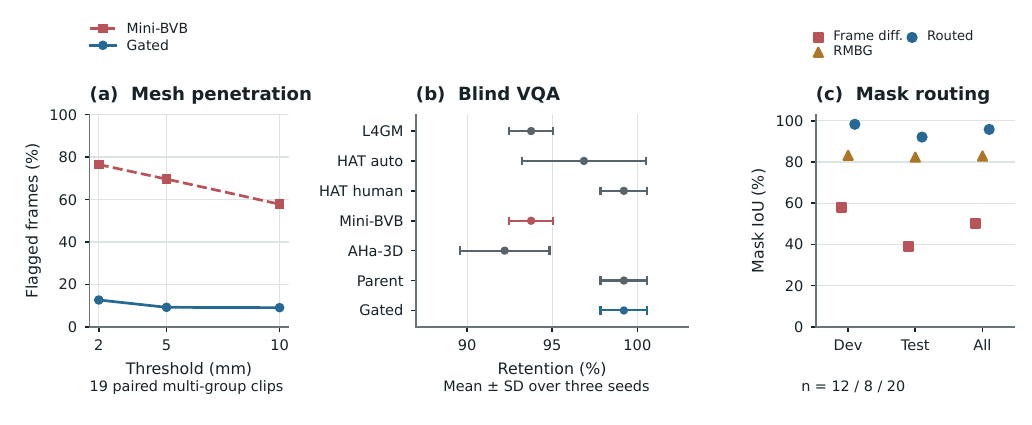}
  \caption{\textbf{Independent validation.} (a) Native-timeline penetration over 19 paired multi-group Core-20 clips at three tolerances. The separate six-ray containment audit gives $30.24\%$ for Mini-BVB and $0.00\%$ for the gated model on Core-20. (b) Blind VQA retention is the mean across three Qwen2.5-VL-7B seeds, with sample standard deviations (1,296 QA evaluations). Mean \texttt{Deform} is 7.11 for Mini-BVB, 7.20 for AHa-3D and 7.43 for the gated model. (c) Mean foreground-mask IoU on the development, held-out and combined cluttered-background sets. The combined set includes the first two splits.}
  \label{fig:sprint}
\end{figure}

\begin{figure}[H]
  \centering
  \includegraphics[width=\textwidth]{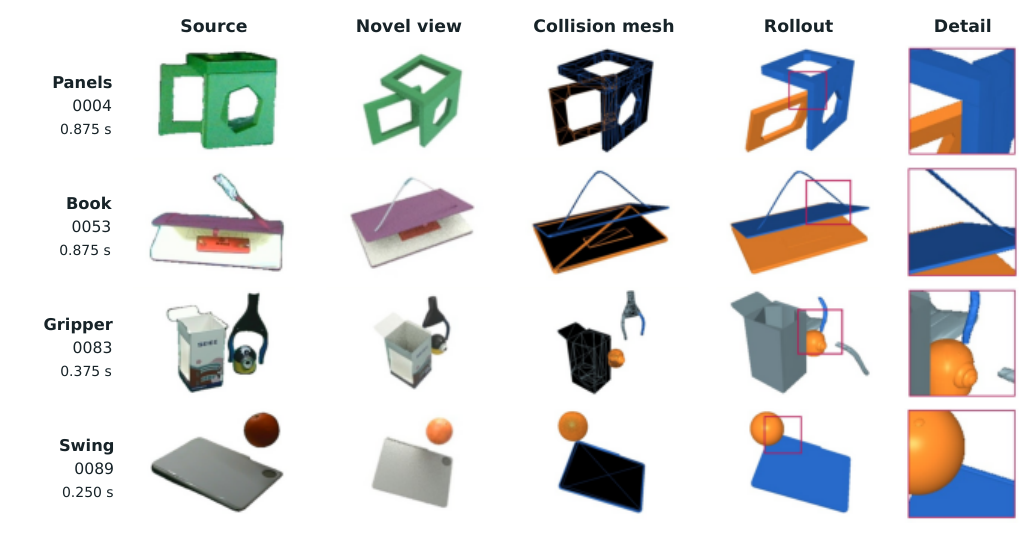}
  \caption{\textbf{Diagnostic MuJoCo~3.3.7 kinematic-to-dynamic stress rollouts on four \textsc{Core-20} assets.} Columns show monocular input RGB, novel view, V-HACD / hollow-shell collision proxy wireframes at $t=0$, and PD-driven MuJoCo rollouts (blue: driven body, orange: unforced passive body, red insets: closest projected region). While topological verification eliminates initial interpenetration explosions ($4\text{--}5\times$ static survival over \textsc{Mini-BVB}), all four displayed trials fail the passive-motion test. Sub-centimeter clearances and uncalibrated friction and mass lead to slip under contact-force transfer.}
  \label{fig:mujoco}
\end{figure}

Table~\ref{tab:app_lineage} archives the complete 10-step co-evolution lineage (\texttt{00\_minibvb\_seed} $\to$ \texttt{09\_prune\_specific\_editors}) governed by \texttt{validate\_candidate.py} and \texttt{gate.py} in \url{https://github.com/zcychar/Harness4D}.
Fig.~\ref{fig:sprint}, Table~\ref{tab:app_sprint}, and Fig.~\ref{fig:mujoco} summarize our extended methodological and physical stress evaluations on \textsc{Core-20}:
(1)~\emph{Threshold \& hyperparameter stability}: Across $2/5/10$\,mm thresholds on 19 paired multi-group \textsc{Core-20} scenes, \ours{} + \texttt{Meta-Harness} cuts inter-group penetration by $63.82$\,pp, $60.40$\,pp, and $48.75$\,pp over \textsc{Mini-BVB} while achieving $0.00\%$ solid containment and $97.54\%$ 4-view CIE~Lab contour discernibility ($\Delta E_{76}\ge 10$; $98.78\%$ at $\Delta E_{76}\ge 5$, $95.50\%$ at $\Delta E_{76}\ge 15$; Fig.~\ref{fig:sprint}a). Perturbing all 6 \texttt{Meta-Harness} weights and veto thresholds by $\pm 25\%$ (729 configs) preserves $98.15\%$ identical scene decisions ($19/20$ worst-case, only \texttt{0089} toggling).
(2)~\emph{Orthogonal Stage-I ablations, Hungarian entity lock \& multi-backbone}: On 12 stratified \textsc{Core-20} episodes (with \texttt{MoGe-2 + CoTracker3} references; partial pairs evaluated on mutually completed RGB assets under quota limits, Table~\ref{tab:app_sprint}a), \texttt{obs4d}-only (\texttt{A2}) and \texttt{check4d}-only (\texttt{A3}) isolate complementary failure modes: \texttt{A3} eliminates penetration ($-36.20$\,pp) without recovering long-horizon memory (\texttt{Long*} $0.258$), whereas \texttt{A2} boosts \texttt{Long*} ($0.651$) while leaving $28.1\%$ penetrations; uniting both (\texttt{A8}) reaches $0.0\%$ penetration, \texttt{Long*} $0.823$ ($+0.616$ over \texttt{A3}), and \texttt{FVD} $758.1$, with consistent gains on \texttt{GPT-6.2-Sol} ($n=11$: $-42.19$\,pp penetration, \texttt{FVD} $1155.0 \to 671.0$). Across 162 \texttt{check4d} calls in 7 entity-locked cohorts, \texttt{entity\_lock.py} logged $0$ false passes and drove $13$ self-repaired recoveries.
(3)~\emph{Cluttered backgrounds \& MuJoCo rollouts}: Adaptive \texttt{foreground.py} routing lifts 20-clip cluttered foreground IoU from $0.5029$ to $0.9583$ ($0.9831$ dev-12, $0.9210$ heldout-8; Fig.~\ref{fig:sprint}c), maintaining $0.0\%$ penetration and $0.0\%$ containment on \texttt{bg\_astra\_a8}. Exporting 60 \textsc{Core-20} scenes to MuJoCo~3.3.7 (Table~\ref{tab:app_sprint}b, Fig.~\ref{fig:mujoco}) yields $4\text{--}5\times$ higher 1\,s gravity stability than \textsc{Mini-BVB} ($4\text{--}5/20$ vs.\ $1/20$), while exposing passive contact-transfer failures ($0/11$) when sub-centimeter clearances meet uncalibrated friction and gravity.

\begin{table}[H]
\centering
\caption{\textbf{Traceable 10-step \texttt{Meta-Harness} evolution lineage (\textsc{Mini-BVB} $\to$ \ours{}) on \textsc{MVOIK-4D}.} Failed (\texttt{rollback}) and over-specialized (\texttt{prune}) branches remain permanently in \texttt{evolution\_summary.jsonl} so future iterations do not repeat dead ends or bloat the general \texttt{harness/} package.}
\label{tab:app_lineage}
\setlength{\tabcolsep}{4.0pt}
\resizebox{\textwidth}{!}{%
\begin{tabular}{@{}llcll@{}}
\toprule
\textbf{Step ID} & \textbf{Parent $\to$ Cohort ($n/N$)} & \textbf{Verdict} & \textbf{Key Paired Measurement} & \textbf{Architectural Invariant / Scientific Lesson} \\
\midrule
\texttt{00\_minibvb\_seed} & — $\to$ \textsc{Drive-20} / \textsc{Core-20} ($20/20$) & \texttt{baseline} & $100\%$ exec; $78.23\%$ / $71.13\%$ pen.; $17.71\%$ / $30.24\%$ contain. & Exit code 0 guarantees runnable \texttt{bpy}, not 3D depth or collision validity. \\
\texttt{01\_frame\_budget} & \texttt{00} $\to$ \textsc{Core-20} ($17/20$ paired) & \texttt{promote} & $16\text{f}\!\to\!24\text{f}$: completion $20/20\!\to\!17/20$; BVH $83.1\%\!\to\!83.3\%$ & Uniform density alone fails to reduce collisions; fix budget at 16 and allocate smarter. \\
\texttt{02\_appearance\_decoupling} & \texttt{01} $\to$ \textsc{Core-20} odd src ($20/20$) & \texttt{rollback} & Global exposure bg RGB err $0.319\!\to\!25.638$ (per-obj \tstar{}: $0.322$) & Gate complement regions (\texttt{bg} $\le 2.0$); decouple appearance per object BSDF. \\
\texttt{03\_event\_window\_sampling} & \texttt{01} $\to$ Equal-budget design ($16\text{f}$) & \texttt{promote} & Configurable $N\!+\!K$ (\texttt{12+4}), \texttt{min\_frame\_gap}, static fallback & Reallocate fixed context toward occlusion/contact transitions without prompt bloat. \\
\texttt{04\_obs4d\_grouped\_check4d} & \texttt{03} $\to$ \textsc{Drive-20} ($20/20$) / \textsc{Core-20} ($19$) & \texttt{promote} & Viol.\ $78.23\%\!\to\!11.15\%$; flat vs.\ grouped BVH: $503$ vs.\ $56\text{f}$ ($413$ seams) & Explicit \texttt{NaN} + grouped BVH slashes overlap; 5-axis check catches \texttt{RGBA} drop ($0.6933$). \\
\texttt{05\_rgb\_modality\_contrast} & \texttt{04} $\to$ \textsc{Drive-20} ($20/20$) & \texttt{promote} & \textsc{V-JEPA} $0.6933\!\to\!\mathbf{0.9003}$; viol.\ $\mathbf{9.48\%}$; contain.\ $\mathbf{0.42\%}$ & Lock self-check to opaque RGB (\texttt{film\_transparent=False}) + BG-relative CIE~Lab contrast. \\
\texttt{06\_distill\_to\_inner\_loop} & \texttt{05} $\to$ \textsc{Core-20} 3-seed blind ($20/20$) & \texttt{distill} & VQA ret.\ $93.76\%\!\to\!\mathbf{99.21\%}$; Rel.\ $6.60\!\to\!\mathbf{6.92}$ ($729$-cfg $98.15\%$) & Fold external host patch stacks inward into single-loop \texttt{check4d} diagnostics. \\
\texttt{07\_anti\_merge\_entity\_lock} & \texttt{06} $\to$ \textsc{Core-20} 7-arm audit ($162$ chk) & \texttt{promote} & \textbf{0 false passes} / 162 checks; $13$ rejected runs self-repaired & Pair grouped BVH with 1-to-1 Hungarian source-track lock + explicit BMesh copy. \\
\texttt{08\_adaptive\_foreground} & \texttt{07} $\to$ \textsc{Cluttered-BG} ($12+8$ clips) & \texttt{promote} & Foregr.\ IoU: dev $0.579\!\to\!\mathbf{0.983}$; holdout $0.390\!\to\!\mathbf{0.921}$; all $\mathbf{0.958}$ & Replace studio-white thresholds with 4-tier RGB-only \texttt{foreground.py} routing. \\
\texttt{09\_prune\_specific\_editors} & \texttt{08} $\to$ Non-rigid dev / \textsc{Core-20} gate & \texttt{prune} & Dev subset wins, but \textsc{Core-20} standalone $\mathcal{K}$: $4/20$ mod, \textbf{0/4 pass} & Strip category scripts \& benchmark constants ($0$ tokens in \texttt{validate\_candidate.py}). \\
\bottomrule
\end{tabular}%
}
\end{table}

\begin{table}[H]
\centering
\caption{\textbf{Paired orthogonal Stage-I ablations, cross-backbone (\texttt{Astra}/\texttt{Sol}) \& cluttered-BG contrasts, and 60-scene MuJoCo~3.3.7 physical rollout audit on \textsc{Core-20}.}}
\label{tab:app_sprint}
\begin{subtable}[t]{0.56\textwidth}
\centering
\caption{Paired Stage-I Orthogonal, Backbone \& Cluttered-BG Contrasts}
\setlength{\tabcolsep}{2.8pt}
\resizebox{\linewidth}{!}{%
\begin{tabular}{@{}lcccccc@{}}
\toprule
\textbf{Paired Contrast (Right $-$ Left)} & \textbf{Common} & \textbf{$\Delta$CLIP} $\uparrow$ & \textbf{$\Delta$Long*} $\uparrow$ & \textbf{$\Delta$Pen.\ (pp)} $\downarrow$ & \textbf{FVD ($L\!\to\!R$)} $\downarrow$ \\
\midrule
\texttt{Astra}: 2D Uniform (\texttt{A0}) $\to$ Full (\texttt{A8}) & 8/12 & \best{+0.055} & \best{+0.596} & \best{$-$39.84} & 1147.0 $\to$ \best{758.1} \\
\texttt{Astra}: \texttt{12+4} (\texttt{A1}) $\to$ +\texttt{obs4d} Open (\texttt{A2}) & 8/12 & +0.037 & +0.508 & $-$10.16 & 1271.4 $\to$ 1041.8 \\
\texttt{Astra}: \texttt{12+4} (\texttt{A1}) $\to$ +\texttt{check4d} Only (\texttt{A3}) & 12/12 & +0.030 & +0.051 & $-$36.20 & 972.0 $\to$ 744.6 \\
\texttt{Astra}: \texttt{obs4d} Open (\texttt{A2}) $\to$ Full (\texttt{A8}) & 8/12 & +0.024 & +0.172 & \best{$-$28.12} & 1041.8 $\to$ \best{758.1} \\
\texttt{Astra}: \texttt{check4d} Only (\texttt{A3}) $\to$ Full (\texttt{A8}) & 8/12 & +0.021 & \best{+0.616} & 0.00 (0\%) & 836.6 $\to$ \best{758.1} \\
\texttt{Astra}: w/o Region Track (\texttt{A5}) $\to$ Full (\texttt{A8}) & 7/12 & +0.011 & +0.039 & $-$0.45 & 910.8 $\to$ \best{846.7} \\
\midrule
\texttt{Sol}: 2D Uniform (\texttt{A0}) $\to$ Full (\texttt{A8}) & 11/12 & \best{+0.041} & +0.216 & \best{$-$42.19} & 1155.0 $\to$ \best{671.0} \\
\texttt{Astra} Full: Clean Studio $\to$ Cluttered-BG & 8/12 & $-$0.015 & $-$0.535 & \best{+0.00} (0\%) & 758.1 $\to$ 860.0 \\
\bottomrule
\end{tabular}%
}
\end{subtable}%
\hfill
\begin{subtable}[t]{0.42\textwidth}
\centering
\caption{60-Scene MuJoCo~3.3.7 Rollouts \& 63-Clip Routing}
\setlength{\tabcolsep}{3.0pt}
\resizebox{\linewidth}{!}{%
\begin{tabular}{@{}lccc@{}}
\toprule
\textbf{MuJoCo / Routing Audit} & \textbf{Mini-BVB} & \textbf{AHa-3D} & \textbf{\ours{}} \\
\midrule
1\,s Gravity Static Survival (/20) $\uparrow$ & 1 / 20 & \best{5 / 20} & \best{5 / 20} (4$_{\text{gate}}$) \\
Upward Pop $>50$\,mm (/20) $\downarrow$ & 5 / 20 & \best{1 / 20} & 2 / 20 \\
Hollow 32-Wall Cups Detected & 6 & 6 & 5 \\
Eligible PD Transport Pairs (/15) & 5 & 10 & \best{11} \\
Strict $\le 30$\,mm Passive Pass & 0 / 5 & 2 / 10 & 0 / 11 \\
\midrule
\multicolumn{2}{@{}l}{729-Config \texttt{Meta-Harness} Invariance} & \multicolumn{2}{c}{\best{98.15\%} (19/20 min)} \\
\multicolumn{2}{@{}l}{63-Clip 16f Rigid False-Trigger Rate} & \multicolumn{2}{c}{\best{0 / 44} (0.0\%)} \\
\bottomrule
\end{tabular}%
}
\end{subtable}
\end{table}

\section{Complete Per-Scene \textsc{Drive-20} and \textsc{Core-20} Reproducibility Ledgers}
\label{app:ledgers}

Tables~\ref{tab:app_drive20} and~\ref{tab:app_core20} provide complete zero-exclusion per-scene metrics across all 40 disjoint \textsc{MVOIK-4D} evaluation episodes, including shader-decoupled \tstar{} \texttt{Meta-Harness} selection outcomes on \textsc{Core-20}.

\begin{table}[H]
\centering
\caption{\textbf{Complete per-scene \textsc{Drive-20} (20/20) breakdown.} Masked PSNR: \textsc{Mini-BVB} / \oursrgba{} / \ours{}; \textsc{V-JEPA~2.1}: \textsc{Mini-BVB} / \posthoc{} / \oursrgba{} / \ours{}; physical and contour columns: \textsc{Mini-BVB} $\to$ \ours{}.}
\label{tab:app_drive20}
\setlength{\tabcolsep}{4pt}
\resizebox{\textwidth}{!}{%
\begin{tabular}{@{}rlccccc@{}}
\toprule
\textbf{\#} & \textbf{Episode ID (\textsc{Drive-20})} & \textbf{4V Mask PSNR (dB)} & \textbf{V-JEPA~2.1 \texttt{vision}} & \textbf{Inter-Grp Pen.} $\downarrow$ & \textbf{6-Ray Contain.} $\downarrow$ & \textbf{Contour Disc.} $\uparrow$ \\
\midrule
1 & \texttt{0022\_shuffle\_3} & 11.65 / 15.09 / \best{13.49} & 0.878 / 0.896 / 0.892 / \best{0.908} & 100.0\% $\to$ \best{25.0\%} & 70.8\% $\to$ \best{0.0\%} & 57.8\% $\to$ \best{92.4\%} \\
2 & \texttt{0023\_shuffle\_5} & 12.73 / 12.78 / \best{12.78} & 0.833 / 0.898 / 0.855 / \best{0.883} & 100.0\% $\to$ \best{0.0\%} & 64.6\% $\to$ \best{0.0\%} & — $\to$ \best{89.0\%} \\
3 & \texttt{0025\_pile\_bricks\_2} & 14.82 / 15.32 / \best{15.23} & 0.886 / 0.818 / 0.571 / \best{0.924} & 64.6\% $\to$ \best{0.0\%} & 0.0\% $\to$ \best{0.0\%} & 97.6\% $\to$ 95.5\% \\
4 & \texttt{0030\_cups\_uncover\_cover\_object} & 13.54 / 13.68 / \best{13.73} & 0.833 / 0.839 / 0.618 / \best{0.891} & 100.0\% $\to$ \best{0.0\%} & 0.0\% $\to$ \best{0.0\%} & 78.5\% $\to$ \best{90.6\%} \\
5 & \texttt{0032\_cups\_cover\_move\_uncover} & 14.83 / 14.87 / \best{14.95} & 0.846 / 0.723 / 0.642 / 0.840 & 100.0\% $\to$ \best{0.0\%} & 4.2\% $\to$ \best{0.0\%} & 67.6\% $\to$ \best{91.0\%} \\
6 & \texttt{0036\_identical\_cups\_cover\_objects\_move} & 14.69 / 14.90 / \best{15.18} & 0.871 / 0.760 / 0.679 / \best{0.946} & 100.0\% $\to$ \best{0.0\%} & 79.2\% $\to$ \best{0.0\%} & 71.3\% $\to$ 69.3\% \\
7 & \texttt{0037\_identical\_cups\_move\_uncovers\_objects} & 14.77 / 14.79 / \best{14.92} & 0.764 / 0.866 / 0.797 / \best{0.903} & 100.0\% $\to$ \best{0.0\%} & 62.5\% $\to$ \best{0.0\%} & 2.0\% $\to$ \best{88.8\%} \\
8 & \texttt{0040\_three\_cups\_change\_position} & 12.48 / 12.80 / \best{15.36} & 0.856 / 0.842 / 0.712 / \best{0.937} & 0.0\% $\to$ \best{0.0\%} & 0.0\% $\to$ \best{0.0\%} & 83.4\% $\to$ \best{89.0\%} \\
9 & \texttt{0042\_cup\_cover\_object\_move} & 16.75 / 17.18 / \best{17.26} & 0.903 / 0.906 / 0.676 / \best{0.955} & 100.0\% $\to$ \best{0.0\%} & 0.0\% $\to$ \best{0.0\%} & 57.9\% $\to$ \best{75.7\%} \\
10 & \texttt{0054\_book\_open\_2} & 15.95 / 16.05 / 15.93 & 0.900 / 0.915 / 0.648 / \best{0.922} & 100.0\% $\to$ \best{0.0\%} & 62.5\% $\to$ \best{0.0\%} & 83.7\% $\to$ \best{94.5\%} \\
11 & \texttt{0055\_book\_open\_3} & 15.64 / 15.99 / \best{15.86} & 0.627 / 0.931 / 0.662 / \best{0.948} & 100.0\% $\to$ \best{0.0\%} & 0.0\% $\to$ \best{0.0\%} & 78.8\% $\to$ \best{93.2\%} \\
12 & \texttt{0056\_box\_open\_6} & 9.64 / 12.78 / \best{14.84} & 0.661 / 0.898 / 0.707 / \best{0.887} & 100.0\% $\to$ \best{0.0\%} & 0.0\% $\to$ \best{0.0\%} & 98.6\% $\to$ \best{99.7\%} \\
13 & \texttt{0058\_box\_open\_16} & 12.55 / 12.13 / \best{12.60} & 0.888 / 0.883 / 0.622 / 0.865 & 100.0\% $\to$ \best{0.0\%} & 0.0\% $\to$ \best{0.0\%} & 87.9\% $\to$ \best{93.0\%} \\
14 & \texttt{0060\_box\_open\_17} & 13.04 / 12.97 / \best{13.20} & 0.895 / 0.888 / 0.794 / 0.870 & 100.0\% $\to$ \best{0.0\%} & 0.0\% $\to$ \best{0.0\%} & 0.7\% $\to$ \best{68.2\%} \\
15 & \texttt{0063\_folder\_open\_2} & 12.87 / 12.91 / \best{12.92} & 0.907 / 0.743 / 0.654 / 0.902 & 70.8\% $\to$ \best{66.7\%} & 0.0\% $\to$ \best{0.0\%} & 92.6\% $\to$ 79.0\% \\
16 & \texttt{0064\_box\_open\_20} & 20.56 / 20.23 / 20.04 & 0.928 / 0.930 / 0.657 / 0.838 & 100.0\% $\to$ \best{87.5\%} & 0.0\% $\to$ \best{0.0\%} & 86.6\% $\to$ 48.0\% \\
17 & \texttt{0067\_box\_open\_23} & 15.08 / 17.13 / \best{15.90} & 0.934 / 0.935 / 0.640 / 0.921 & 100.0\% $\to$ \best{0.0\%} & 6.2\% $\to$ \best{0.0\%} & 80.4\% $\to$ \best{90.9\%} \\
18 & \texttt{0090\_apple\_swing\_1} & 15.24 / 15.51 / \best{15.99} & 0.844 / 0.921 / 0.677 / 0.853 & 16.7\% $\to$ \best{0.0\%} & 0.0\% $\to$ \best{0.0\%} & 99.0\% $\to$ 91.6\% \\
19 & \texttt{0093\_glue\_swing\_1} & 15.42 / 15.40 / \best{15.50} & 0.907 / 0.921 / 0.672 / \best{0.924} & 6.2\% $\to$ \best{0.0\%} & 0.0\% $\to$ \best{0.0\%} & 98.4\% $\to$ 90.7\% \\
20 & \texttt{0094\_strawberry\_swing\_1} & 14.55 / 15.30 / \best{14.94} & 0.896 / 0.896 / 0.693 / 0.891 & 6.2\% $\to$ 10.4\% & 4.2\% $\to$ 8.3\% & 99.9\% $\to$ 85.2\% \\
\midrule
& \textbf{Mean (20/20 Complete)} & 14.34 / 14.89 / \best{15.03} & 0.853 / 0.870 / 0.693 / \best{0.900} & 78.2\% $\to$ \best{9.5\%} & 17.7\% $\to$ \best{0.4\%} & 74.9\% $\to$ \best{85.8\%} \\
\bottomrule
\end{tabular}%
}
\end{table}

\begin{table}[H]
\centering
\caption{\textbf{Complete per-scene \textsc{Core-20} Stage~I/II execution and shader-decoupled \tstar{} \texttt{Meta-Harness} selection ledger ($n=20$).} Asterisk ($^*$) marks Stage~I turn-capped scenes retaining verified replayable assets; final column lists the \tstar{} gate decision and veto reason.}
\label{tab:app_core20}
\setlength{\tabcolsep}{4.0pt}
\resizebox{\textwidth}{!}{%
\begin{tabular}{@{}llcccccc@{}}
\toprule
\textbf{Category} & \textbf{Episode ID (\textsc{Core-20})} & \textbf{\texttt{check4d}} & \textbf{Modules} & \textbf{Grp Pen.\ (5\,mm)} & \textbf{4V Contour} & \textbf{Source Gain $S(b)$} & \textbf{\tstar{} \texttt{Meta} Choice} \\
\midrule
\multirow{5}{*}{Rigid Contact}
 & \texttt{0004\_brick\_fall\_1} & 2 & \texttt{F\tstar{}} & 0.0\% & 100.0\% & $+0.3380$ & \texttt{F\tstar{}CD} \\
 & \texttt{0005\_brick\_fall\_2} & 2 & \tstar{} & 0.0\% & 100.0\% & $+0.0329$ & \texttt{F\tstar{}CD} \\
 & \texttt{0020\_shuffle\_1} & 2 & \texttt{F\tstar{}} & 0.0\% & 100.0\% & $+0.0747$ & \texttt{F\tstar{}CD} \\
 & \texttt{0021\_shuffle\_2} & 3$^*$ & \texttt{F\tstar{}C} & 21.9\% & 99.8\% & $-0.2191$ & \texttt{base} (veto: pairs/IoU) \\
 & \texttt{0089\_orange\_swing\_1} & 1 & \tstar{} & 0.0\% & 98.1\% & $-0.0019$ & \texttt{base} ($S < 0.003$; \texttt{+M} avail.) \\
\midrule
\multirow{5}{*}{Articulated}
 & \texttt{0051\_box\_open\_1} & 2 & \texttt{F\tstar{}} & 0.0\% & 99.1\% & $+0.1199$ & \texttt{F\tstar{}CD} \\
 & \texttt{0052\_box\_open\_5} & 2 & \tstar{} & 0.0\% & 100.0\% & $+0.0112$ & \texttt{F\tstar{}CD} \\
 & \texttt{0053\_book\_open\_1} & 3 & \tstar{} & 0.0\% (1 grp) & 95.6\% & $+0.0323$ & \texttt{F\tstar{}CD} \\
 & \texttt{0062\_folder\_open\_1} & 2 & \tstar{} & 0.0\% & 97.1\% & $+0.1605$ & \texttt{F\tstar{}CD} \\
 & \texttt{0073\_box\_in\_box\_rotate\_1} & 1 & \tstar{} & 0.0\% & 100.0\% & $+0.1262$ & \texttt{F\tstar{}CD} \\
\midrule
\multirow{5}{*}{Deform./Topo.}
 & \texttt{0000\_cut\_apple\_1} & 1$^*$ & \tstar{} & 53.1\% & 95.8\% & $+0.0737$ & \texttt{F\tstar{}CD} \\
 & \texttt{0001\_cut\_banana\_1} & 4 & \texttt{F\tstar{}D} & 0.0\% & 98.7\% & $+0.0292$ & \texttt{base} (veto: $+25\text{f}$ BVH) \\
 & \texttt{0010\_peel\_pear\_1} & 3 & \tstar{} & 0.0\% & 97.4\% & $+0.0916$ & \texttt{F\tstar{}CD} \\
 & \texttt{0014\_press\_ball\_1} & 1$^*$ & \texttt{\tstar{}D} & 100.0\% & 98.7\% & $+0.0257$ & \texttt{F\tstar{}CD} \\
 & \texttt{0016\_press\_toy\_1} & 3 & \tstar{} & 0.0\% & 99.9\% & $+0.0499$ & \texttt{F\tstar{}CD} \\
\midrule
\multirow{5}{*}{Occlusion Mem.}
 & \texttt{0028\_cup\_cover\_object} & 2 & \tstar{} & 0.0\% & 98.0\% & $+0.0828$ & \texttt{F\tstar{}CD} \\
 & \texttt{0029\_cups\_uncover\_object} & 3 & \texttt{F\tstar{}} & 0.0\% & 96.1\% & $+0.0212$ & \texttt{base} (veto: $\Delta E_{76}$) \\
 & \texttt{0043\_cups\_move\_uncover\_object} & 5 & \tstar{} & 0.0\% & 98.7\% & $+0.0277$ & \texttt{F\tstar{}CD} \\
 & \texttt{0083\_put\_toy\_in\_box\_1} & 4 & \texttt{F\tstar{}C} & 0.0\% & 96.2\% & $+0.0471$ & \texttt{F\tstar{}CD} \\
 & \texttt{0097\_minion\_in\_box\_turn\_1} & 3 & \texttt{F\tstar{}} & 0.0\% & 81.6\% & $-0.0932$ & \texttt{base} (veto: IoU/Edge) \\
\bottomrule
\end{tabular}%
}
\end{table}

\end{document}